\documentclass{article}
\usepackage{arxiv}
\usepackage[utf8]{inputenc} 
\usepackage[T1]{fontenc}    
\usepackage{hyperref}       
\usepackage{url}            
\usepackage{booktabs}       
\usepackage{amsfonts}       
\usepackage{nicefrac}       
\usepackage{microtype}      
\usepackage{lipsum}		
\usepackage{graphicx}
\usepackage{natbib}
\usepackage{doi}
\usepackage{amsmath}
\usepackage{amssymb}
\usepackage{algorithm}
\usepackage{algpseudocode}
\usepackage{booktabs}
\usepackage{graphicx}
\usepackage{tabularx}
\usepackage[none]{hyphenat}
\title{QIFSXAI-CGM: Reliability-Aware Quantum-Inspired Feature Selection for Glucose Estimation and Glycemic State Classification from Multimodal Wearable Signals}

\author{ \href{https://orcid.org/0000-0001-6626-4189}{\includegraphics[scale=0.06]{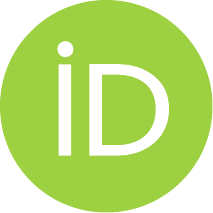}\hspace{1mm}Md Shohel Rana}\thanks{Md Shohel Rana is an Assistant Professor in the School of Computing 
at Georgia Southern University, Statesboro, GA, USA, and the Principal 
Investigator of the Reliable AI for Next-generation Applications (RANA) Lab. 
Corresponding author: \texttt{mrana@georgiasouthern.edu}.} \\
	School of Computing\\
	Georgia Southern University\\
	Statesboro, GA 30458 \\
	\texttt{mrana@georgiasouthern.edu} \\
	\And
	\href{https://orcid.org/0000-0002-3207-9855}{\includegraphics[scale=0.06]{orcid.pdf}\hspace{1mm}Tanoy Debnath} \\
	School of Computing\\
	Georgia Southern University\\
	Statesboro, GA 30458 \\
	\texttt{td17382@georgiasouthern.edu} \\
}

\renewcommand{\shorttitle}{\textit{arXiv} Template}

\hypersetup{
pdftitle={A template for the arxiv style},
pdfsubject={q-bio.NC, q-bio.QM},
pdfauthor={David S.~Hippocampus, Elias D.~Striatum},
pdfkeywords={First keyword, Second keyword, More},
}

\begin{document}
\maketitle

\begin{abstract}
	Accurate glucose estimation from wearable physiological signals remains challenging, particularly in underrepresented glycemic ranges. Conventional feature-selection methods primarily optimize aggregate predictive performance, potentially overlooking substantial errors at glycemic extremes. This study introduces QIFSXAI-CGM, a reliability-aware quantum-inspired feature-selection framework integrating global and worst-range regression errors, feature redundancy, selector consensus, and modality-aware acquisition burden under an exact feature-budget constraint. Preliminary reliability-aware local-search (RA-LS) experiments on a recorded-group-held-out PhysioCGM-derived benchmark retain 10 of 27 candidate features and achieve a mean absolute error (MAE) of 20.05 mg/dL, compared with 23.31 mg/dL for QIFSXAI-REG and 21.12 mg/dL for mutual-information selection. Worst-range MAE decreases from 65.36 to 51.81 mg/dL relative to QIFSXAI-REG, while a paired recorded-group bootstrap yields an MAE difference of $-3.27$ mg/dL (95\% interval: $[-3.87,-2.65]$). Direct five-state classification using the selected features achieves a macro-F1 score of 0.734 and a quadratic-weighted kappa of 0.777. Nevertheless, regression predictions remain concentrated within the target glucose range, limiting hypoglycemia recognition. These findings motivate reliability-aware feature selection while emphasizing the distinction between numerical accuracy and glycemic state recognition. Validation of the integrated optimizer, authenticated participant-independent evaluation, and prospective synchronized measurements remain necessary before clinical application.
\end{abstract}


\section{Introduction}
\label{sec:intro}
Glucose monitoring plays a central role in diabetes management by characterizing glucose concentrations, glycemic variability, and excursions beyond clinically recommended ranges. Unlike binary diabetes screening, continuous-valued glucose estimation preserves information about the magnitude and severity of glycemic disturbances. Current clinical guidelines emphasize glucose-range thresholds at 54, 70, 180, and 250~mg/dL for characterizing hypoglycemia, target-range glucose, and hyperglycemia \cite{ada2026glycemic,battelino2019targets}. Although commercial continuous glucose monitoring (CGM) systems provide frequent glucose measurements, their dependence on skin-penetrating sensors has motivated research into non-invasive optical and wearable physiological sensing.

Wearable signals, including photoplethysmography (PPG), electrodermal activity (EDA), skin temperature, heart rate, and movement, provide indirect information about glucose-associated physiological responses \cite{quamer2025physiocgm}. However, these measurements are influenced by behavioral, environmental, and interindividual factors, making glucose estimation particularly challenging across previously unseen participants \cite{prakash2026uncertainty}. Combining physiological modalities may improve predictive performance but also introduces feature redundancy, acquisition requirements, and potentially non-generalizable associations.

A further challenge arises from the unequal distribution of glucose observations across clinically meaningful ranges. Conventional feature-selection methods primarily consider statistical relevance, redundancy, and aggregate predictive performance \cite{guyon2003introduction,peng2005feature,kohavi1997wrappers}. Consequently, a feature subset that minimizes overall regression error may remain inadequate for underrepresented hypoglycemic and hyperglycemic observations. This limitation is closely related to imbalanced regression and worst-group predictive optimization \cite{yang2021delving,sagawa2020distributionally}.

Our previous QIFSXAI framework addressed compact clinical feature selection by jointly considering predictive utility, redundancy, selector consensus, and acquisition burden \cite{debnath2026qifsxai}. In the earlier binary glucose-screening experiment, an eight-feature subset retained an AUPRC of 0.971 and an AUROC of 0.947, compared with 0.976 and 0.955, respectively, for the full feature set, representing a 72.4\% reduction in feature count. However, preserving binary screening performance does not establish whether a compact representation can accurately estimate glucose concentrations across clinically meaningful ranges.

To address this limitation, we introduce QIFSXAI-CGM, a reliability-aware quantum-inspired feature-selection framework for continuous-valued glucose estimation and complementary five-state glycemic classification. The proposed formulation integrates aggregate regression error and worst-range predictive risk with the structural components of QIFSXAI under an exact feature-budget constraint. Here, reliability refers to predictive performance across observed glycemic ranges rather than clinical safety or calibrated predictive uncertainty.

The evaluation uses a multimodal benchmark containing 15,720 recorded and synthetic observations integrating optical, wearable physiological, and demographic attributes from five underlying sources \cite{rahman2026multimodal}. To avoid conflating synthetic optical performance with authentic sensing evidence, the primary analysis focuses on PhysioCGM-derived wearable observations, while synthetic optical and pooled analyses provide supplementary evidence. Because the merged recorded-group identifiers have not been authenticated against the original participant identities, the preliminary evaluation does not establish participant-independent generalization.

\subsection{Research Questions}

This study addresses three research questions:

\begin{itemize}
    \item \textbf{RQ1: Compactness and predictive reliability.} Can reliability-aware feature selection improve aggregate and worst-range glucose estimation errors under an exact feature-budget constraint?
    \item \textbf{RQ2: Methodological contribution.} What are the individual contributions of the reliability-aware objective, structural feature-selection criteria, and quantum-inspired search mechanism to predictive and computational performance?
    \item \textbf{RQ3: Glycemic recognition and generalization.} To what extent do the selected physiological features support glycemic state recognition, feature stability, and generalization across evaluation conditions?
\end{itemize}

\subsection{Research Contributions}

The principal contributions of this study are:

\begin{itemize}
    \item \textbf{Reliability-aware feature-selection formulation:} An exact-budget extension of QIFSXAI integrating aggregate and worst-range regression errors with feature redundancy, selector consensus, and modality-aware acquisition burden.
    \item \textbf{Quantum-inspired constrained optimization:} A probabilistic search formulation incorporating exact-budget conditional sampling and elite-guided angular updates to investigate structured feature-subset optimization.
    \item \textbf{Provenance-aware glucose estimation and classification:} A comparative evaluation of compact physiological representations for numerical glucose estimation and five-state glycemic recognition, supported by range-specific error analysis, feature stability, and recorded-group robustness assessment.
\end{itemize}


\section{Related Work}
\label{sec:related_work}

\subsection{Multimodal Glucose Estimation}
\label{subsec:multimodal_glucose}

Non-invasive glucose estimation has been investigated through optical sensing and wearable physiological measurements, including PPG, ECG, EDA, skin temperature, heart rate, and movement. Quamer et al. \cite{quamer2025physiocgm} introduced PhysioCGM, a dataset containing synchronized wearable physiological signals and reference CGM measurements from ten participants with type~1 diabetes. Using this dataset, Prakash et al. \cite{prakash2026uncertainty} investigated uncertainty-aware glucose estimation and reported substantial performance differences between observation-level and participant-independent evaluation, highlighting the difficulty of generalizing physiological associations across individuals.

Optical sensing provides a complementary direction for investigating non-invasive glucose estimation. Nguyen et al.~\cite{nguyen2025opensource} developed an open-source system incorporating red and near-infrared measurements at 660 and 940~nm under controlled experimental conditions. In our earlier work, Rana and Sung~\cite{rana2026comsol} introduced a COMSOL-based digital twin for Raman--NIR glucose sensing, integrating optical propagation, spectral filtering, detector response, and thermal analysis to guide experimental prototyping and subsequent multimodal glucose estimation. Complementing these efforts, Rahman and Rana~\cite{rahman2026multimodal} introduced a heterogeneous multimodal benchmark integrating optical, wearable physiological, and demographic attributes. However, combining recorded and synthetic measurements requires careful provenance control because predictive relationships embedded in statistically generated attributes may not reflect authentic physiological acquisition. These considerations motivate separate evaluation of native wearable measurements and synthetic optical evidence.

\subsection{Reliability-Aware Feature Selection}
\label{subsec:reliability_feature_selection}

Feature selection reduces dimensionality by identifying informative predictors while limiting redundancy and computational burden. Established approaches include statistical filter methods, wrapper-based selection, and embedded techniques \cite{guyon2003introduction,kohavi1997wrappers}. The minimum-redundancy maximum-relevance (mRMR) formulation further balances predictive relevance against inter-feature redundancy \cite{peng2005feature}. Our previous QIFSXAI framework extends these principles by jointly considering predictive utility, redundancy, selector consensus, and acquisition burden for compact clinical feature selection \cite{debnath2026qifsxai}.

Nevertheless, feature-selection objectives based primarily on aggregate predictive accuracy may overlook disproportionate errors in underrepresented regions of continuous targets. Yang et al. \cite{yang2021delving} investigated this problem through deep imbalanced regression, while Sagawa et al. \cite{sagawa2020distributionally} examined worst-group performance through distributionally robust optimization. These studies provide methodological foundations for incorporating range-dependent predictive risk into feature selection rather than addressing imbalance exclusively through downstream model training.

Glucose estimation also requires distinguishing numerical prediction accuracy from glycemic state recognition. Clinically established glucose thresholds provide meaningful categories for evaluating hypoglycemia and hyperglycemia \cite{ada2026glycemic,battelino2019targets}, while ordinal classification recognizes the ordered relationships among target categories \cite{frank2001simple}. Accordingly, evaluating both continuous regression and direct glycemic classification provides complementary evidence of feature utility.

\subsection{Quantum-Inspired Optimization and Research Gap}
\label{subsec:quantum_research_gap}

Exact-budget feature selection constitutes a combinatorial optimization problem for which exhaustive enumeration becomes increasingly impractical as dimensionality grows. Han and Kim \cite{han2002quantum} introduced quantum-inspired evolutionary optimization using probability-amplitude representations and iterative search-state updates. Quadratic unconstrained binary optimization (QUBO) provides another formulation for discrete feature selection \cite{mucke2023feature}, while the quantum approximate optimization algorithm (QAOA) offers a related quantum optimization approach \cite{farhi2014quantum}. However, quantum-inspired parameterizations and simulated quantum optimization do not independently establish computational advantage over classical search methods.

The reviewed literature establishes important foundations for multimodal glucose estimation, compact feature selection, imbalanced regression, and combinatorial optimization. The research gap addressed here concerns their integration: selecting a compact physiological representation that jointly considers aggregate regression accuracy, worst-range predictive risk, structural feature properties, and acquisition requirements while retaining utility for glycemic state recognition. QIFSXAI-CGM investigates this problem through an integrated reliability-aware objective and exact-budget quantum-inspired search, supported by provenance-aware evaluation and controlled comparisons with conventional feature-selection and optimization methods.


\section{Dataset and Problem Formulation}
\label{sec:data_provenance}

\subsection{Dataset and Measurement Provenance}
\label{subsec:dataset_description}
\label{subsec:source_provenance}
\label{subsec:data_integrity}

The present study uses a multimodal benchmark containing 15,720 records from five underlying data sources, comprising approximately 56.1\% real-world sensor recordings and 43.9\% statistically modeled synthetic observations \cite{rahman2026multimodal}. The benchmark integrates optical attributes at 660~nm (red) and 940~nm (near-infrared), the derived wavelength ratio, heart rate, blood volume pulse (BVP), electrodermal activity (EDA), wrist temperature, movement-related measurements, demographic information, and reference glucose concentrations.

Because these attributes do not necessarily represent simultaneously acquired physiological measurements, the evaluation distinguishes three analytical settings: (i) Nature-labeled source-controlled synthetic optical observations; (ii) PhysioCGM-derived wearable observations; and (iii) the pooled canonical benchmark. The second setting serves as the primary evaluation because the original PhysioCGM dataset contains recorded wearable physiological signals and reference CGM measurements from ten participants with type~1 diabetes followed for up to 17 days \cite{quamer2025physiocgm}.

The original PhysioCGM acquisition protocol does not include synchronized 660/940~nm spectroscopic glucose measurements. Moreover, the recorded-group identifiers in the merged benchmark have not been authenticated against the original participant identities. Accordingly, these identifiers are used for partitioning and clustered resampling rather than establishing participant-independent evaluation.

To reduce target leakage, duplicate glucose fields, glucose-derived binary labels, and other identified target-encoding variables are excluded from the candidate feature space. Source, provenance, group, and timestamp metadata are retained for analytical partitioning and interpretation rather than used as physiological predictors. Residual dependencies introduced during synthetic feature generation and source harmonization remain subject to provenance auditing.

\subsection{Glucose Estimation and Glycemic State Definition}
\label{subsec:target_construction}
\label{subsec:glycemic_distribution}

Unlike the original binary screening formulation, this study considers continuous-valued glucose concentration $y_i>0$ as the primary prediction target. Following established clinical glucose thresholds \cite{ada2026glycemic,battelino2019targets}, each observation is additionally assigned to one of five ordered glycemic states:

\begin{equation}
g(y_i)=
\begin{cases}
0, & y_i<54,\\
1, & 54\leq y_i<70,\\
2, & 70\leq y_i\leq180,\\
3, & 180<y_i\leq250,\\
4, & y_i>250,
\end{cases}
\label{eq:states}
\end{equation}

where glucose concentrations are expressed in mg/dL. States 0--4 represent level-2 hypoglycemia, level-1 hypoglycemia, target-range glucose, level-1 hyperglycemia, and level-2 hyperglycemia, respectively. Level-3 hypoglycemia is excluded because it is defined by clinical assistance requirements rather than a numerical glucose threshold.

\begin{figure}[t]
    \centering
    \includegraphics[width=0.85\linewidth]{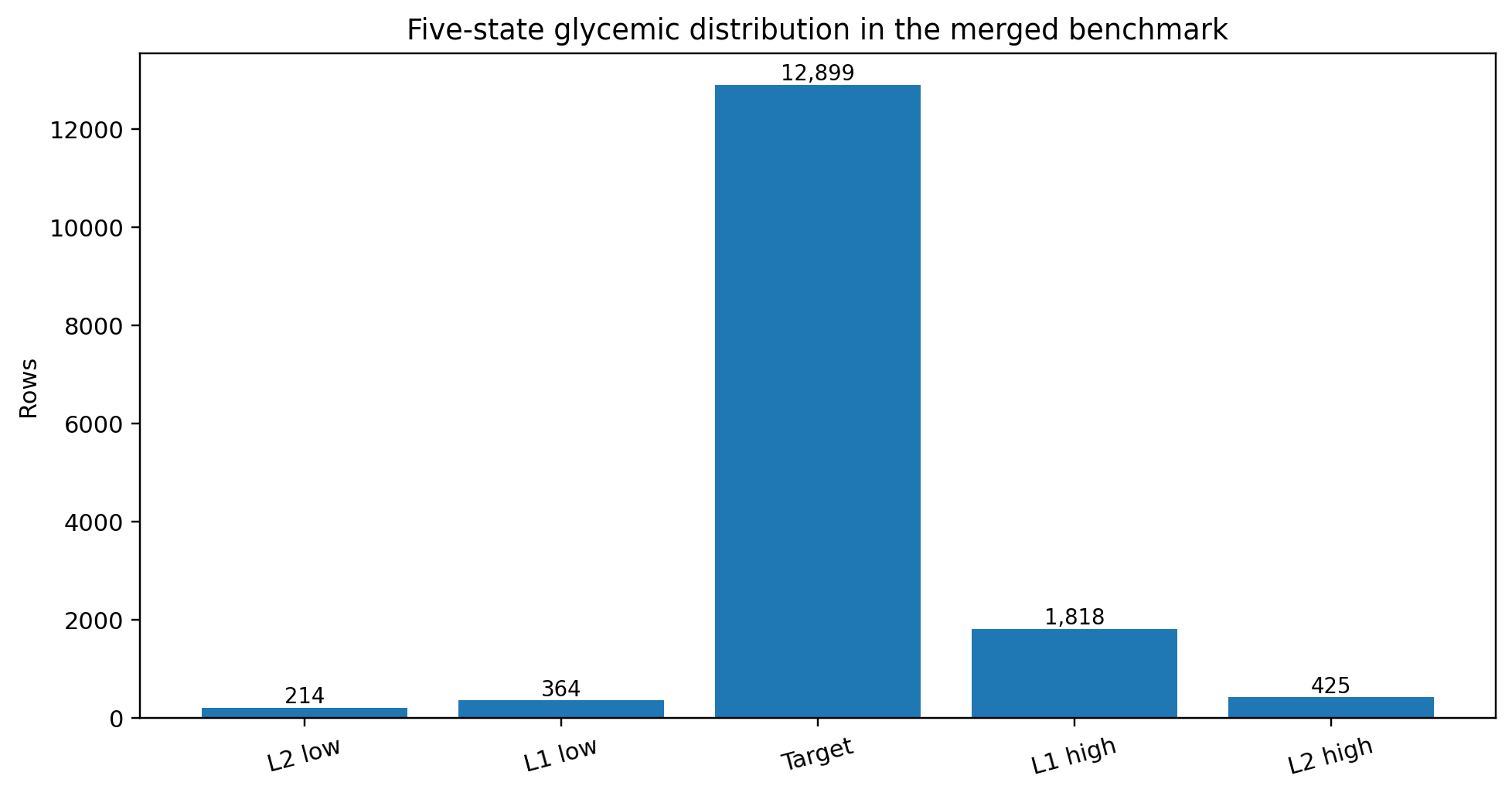}
    \caption{Distribution of the five glycemic states across the multimodal benchmark, illustrating substantial underrepresentation of hypoglycemic and hyperglycemic observations.}
    \label{fig:state-dist}
\end{figure}

As illustrated in Fig.~\ref{fig:state-dist}, the five states contain 214, 364, 12,899, 1,818, and 425 observations, respectively, with 82.05\% of all records belonging to the target range. This imbalance motivates reliability-aware feature selection because aggregate mean absolute error (MAE) is a frequency-weighted combination of range-specific errors:

\begin{equation}
    \mathrm{MAE}_{\mathrm{global}}
    =\sum_{r\in\mathcal{R}_{\mathrm{obs}}}
    \pi_r\mathrm{MAE}_r,
    \label{eq:weighted_mae}
\end{equation}

where $\mathcal{R}_{\mathrm{obs}}$ denotes the observed glycemic states, $\pi_r=N_r/N$ is the empirical proportion of state $r$, and $\mathrm{MAE}_r$ is its corresponding prediction error. Consequently, favorable aggregate accuracy may conceal substantial errors in underrepresented glucose ranges \cite{yang2021delving,sagawa2020distributionally}.

\subsection{Exact-Budget Feature Selection}
\label{subsec:problem_formulation}

Let $\mathcal{D}=\{(\mathbf{x}_i,y_i,c_i)\}_{i=1}^{N}$ denote the predictive dataset, where $\mathbf{x}_i\in\mathbb{R}^{d}$ represents the candidate feature vector, $y_i$ is the reference glucose concentration, and $c_i=g(y_i)$ is its corresponding glycemic state. Each record additionally retains source, provenance, recorded-group, and available timestamp metadata.

Feature selection is formulated using a binary mask $\mathbf{z}\in\{0,1\}^{d}$, where $z_j=1$ indicates selection of feature $j$. The selected subset and feasible search space are defined as

\begin{equation}
\begin{aligned}
    S(\mathbf{z})&=\{j:z_j=1\},\\
    \Omega_k&=\left\{\mathbf{z}\in\{0,1\}^{d}:
    \sum_{j=1}^{d}z_j=k\right\},
\end{aligned}
\label{eq:feasible_space}
\end{equation}

where $k$ denotes the exact feature budget. The primary preliminary experiment considers $d=27$ and $k=10$, yielding $\binom{27}{10}=8,436,285$ feasible subsets and a 63.0\% reduction in feature count.

Given a selected subset $S$, continuous glucose estimation and complementary glycemic state recognition are formulated as

\begin{equation}
\begin{aligned}
    \hat{y}_i &= f_{\theta}(\mathbf{x}_{i,S}),\\
    \hat{c}_i^{\mathrm{reg}} &= g(\hat{y}_i),\\
    \hat{c}_i^{\mathrm{cls}} &=
    \arg\max_{r\in\mathcal{R}}
    p_{\phi}(c_i=r\mid\mathbf{x}_{i,S}),
\end{aligned}
\label{eq:prediction_tasks}
\end{equation}

where $f_{\theta}$ denotes the regression model, $p_{\phi}$ denotes the separate classification model, and $\mathcal{R}=\{0,1,2,3,4\}$. Both prediction tasks use the same selected feature representation. The resulting optimization problem seeks a compact subset that preserves aggregate predictive utility while reducing disproportionate errors across clinically meaningful glycemic ranges.


\section{Proposed QIFSXAI-CGM Framework}
\label{sec:methodology}

\begin{figure*}[!h]
    \centering
    \includegraphics[width=0.9\linewidth]{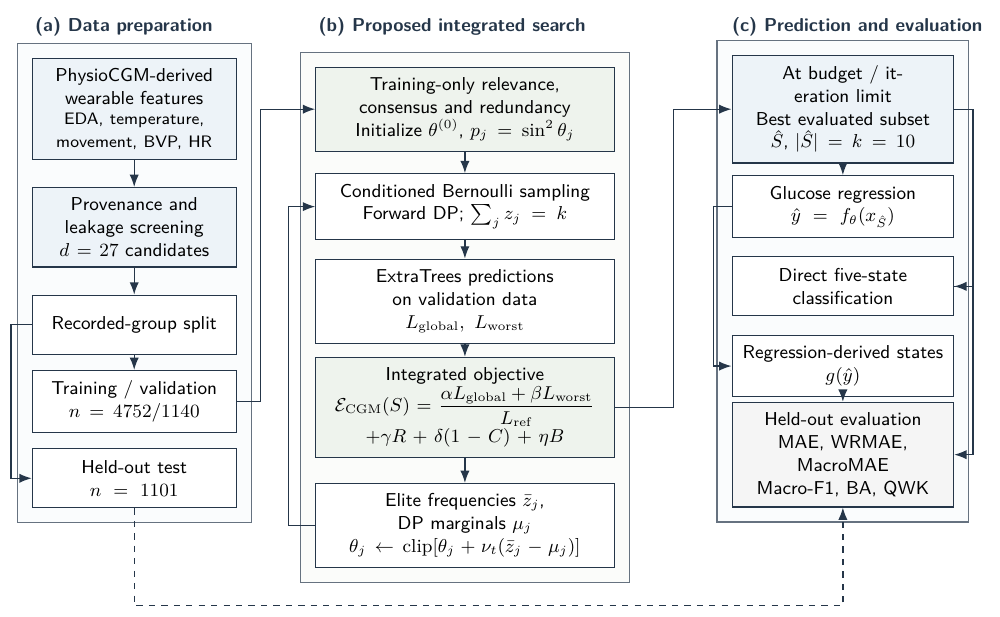}
    \caption{Overview of the proposed QIFSXAI-CGM framework, illustrating provenance-aware data preparation, reliability-aware exact-budget feature optimization, and complementary glucose estimation and glycemic state classification.}
    \label{fig:framework}
\end{figure*}

QIFSXAI-CGM extends the original QIFSXAI framework \cite{debnath2026qifsxai} by incorporating glycemic-range-dependent predictive risk into compact feature selection. The framework jointly considers predictive accuracy, worst-range error, feature redundancy, selector consensus, and acquisition burden under an exact feature-budget constraint. Three configurations are distinguished: the original regression adaptation (QIFSXAI-REG), the preliminary reliability-aware local search (RA-LS), and the proposed integrated quantum-inspired optimization framework. Figure~\ref{fig:framework} illustrates the overall architecture of the proposed QIFSXAI-CGM framework, from provenance-aware data preparation to reliability-aware feature optimization and downstream predictive evaluation.

\subsection{Reliability-Aware Feature Selection}

The original QIFSXAI regression adaptation evaluates an exact-$k$ feature subset $S$ using the energy function

\begin{equation}
\begin{aligned}
    E(S)={}&\alpha\frac{\mathrm{MAE}_{\mathrm{inner}}(S)}
    {\mathrm{MAE}_{\mathrm{dummy}}}\\
    &+\gamma R(S)+\delta[1-C(S)]+\eta B(S),
\end{aligned}
\label{eq:qifsxai}
\end{equation}

where $R(S)$, $C(S)$, and $B(S)$ denote feature redundancy, selector consensus, and acquisition burden, respectively. Although this formulation considers aggregate predictive accuracy and structural feature properties, it does not explicitly account for disproportionate prediction errors across glycemic ranges.

Let $\mathcal{V}$ denote the validation observation set, $\mathcal{V}_r=\{i\in\mathcal{V}:g(y_i)=r\}$ denote observations belonging to reference glycemic state $r$, and $\mathcal{R}_{\mathrm{obs}}=\{r\in\mathcal{R}:|\mathcal{V}_r|>0\}$ denote the observed states. Given a candidate subset $S$, global, range-specific, and worst-range predictive risks are defined as

\begin{equation}
\begin{aligned}
    L_{\mathrm{global}}(S)&=
    \frac{1}{|\mathcal{V}|}
    \sum_{i\in\mathcal{V}}|y_i-\hat{y}_i(S)|,\\
    L_r(S)&=
    \frac{1}{|\mathcal{V}_r|}
    \sum_{i\in\mathcal{V}_r}|y_i-\hat{y}_i(S)|,\\
    L_{\mathrm{worst}}(S)&=
    \max_{r\in\mathcal{R}_{\mathrm{obs}}}L_r(S).
\end{aligned}
\label{eq:predictive_risks}
\end{equation}

The worst-range criterion increases the influence of poorly estimated glycemic states during feature-subset evaluation, counteracting the dominance of frequently represented glucose ranges in aggregate MAE. However, its empirical stability depends on the number of validation observations within each state.

To investigate range-dependent predictive risk independently of the original structural components, the preliminary RA-LS method employs the objective

\begin{equation}
    J(S)=L_{\mathrm{global}}(S)
    +\lambda L_{\mathrm{worst}}(S),
    \qquad |S|=k,
    \label{eq:reliability}
\end{equation}

where $\lambda\geq0$ controls the contribution of worst-range prediction error. RA-LS initializes the subset using mutual-information ranking and evaluates one-for-one feature exchanges within a ranked candidate shortlist. The preliminary implementation uses $k=10$ and $\lambda=0.30$.

Building on these formulations, QIFSXAI-CGM integrates range-dependent predictive risk into the original structural objective:

\begin{equation}
\begin{aligned}
    \mathcal{E}_{\mathrm{CGM}}(S)={}&
    \alpha\frac{L_{\mathrm{global}}(S)}{L_{\mathrm{ref}}}
    +\beta\frac{L_{\mathrm{worst}}(S)}{L_{\mathrm{ref}}}\\
    &+\gamma R(S)+\delta[1-C(S)]\\
    &+\eta B(S),
\end{aligned}
\label{eq:integrated_reliability}
\end{equation}

where $L_{\mathrm{ref}}>0$ denotes the validation MAE of a dummy regressor fitted exclusively using the corresponding training data. The nonnegative coefficients $(\alpha,\beta,\gamma,\delta,\eta)$ control the contributions of the five objective components. The resulting optimization problem is

\begin{equation}
    S_{\mathrm{CGM}}^{*}=
    \arg\min_{\substack{S\subseteq\mathcal{F}\\|S|=k}}
    \mathcal{E}_{\mathrm{CGM}}(S),
    \label{eq:integrated_optimization}
\end{equation}

where $\mathcal{F}=\{1,\ldots,d\}$ denotes the eligible candidate feature indices.

The integrated objective recovers QIFSXAI-REG when $\beta=0$, provided that the normalization, validation protocol, and structural definitions remain unchanged. Similarly, setting $\gamma=\delta=\eta=0$ with $\alpha>0$ recovers the RA-LS objective up to positive scaling, where $\lambda=\beta/\alpha$. These relationships enable controlled ablation of the reliability and structural components under a common optimization mechanism.


\subsection{Structural Feature-Selection Criteria}
\label{subsec:structural_components}

The structural components quantify complementary properties of a selected feature subset beyond downstream predictive accuracy.

\textbf{Feature redundancy.} Redundancy is quantified using the average absolute pairwise correlation among selected features:

\begin{equation}
    R(S)=\frac{2}{k(k-1)}
    \sum_{\substack{j<\ell\\j,\ell\in S}}
    |\rho_{j\ell}|,
    \label{eq:feature_redundancy}
\end{equation}

for $k\geq2$, with $R(S)=0$ when $k=1$. Here, $\rho_{j\ell}$ denotes the training-derived correlation between features $j$ and $\ell$. Lower values indicate reduced linear redundancy.

\textbf{Selector consensus.} Let $v_{jm}$ denote the relevance score assigned to feature $j$ by selector $m$, where $m=1,\ldots,M$. After orienting all scores so that larger values indicate greater relevance, feature-level and subset-level consensus are defined as

\begin{equation}
\begin{aligned}
    \widetilde{v}_{jm}&=
    \frac{v_{jm}-\min_{\ell}v_{\ell m}}
    {\max_{\ell}v_{\ell m}-\min_{\ell}v_{\ell m}+\epsilon},\\
    c_j^{\mathrm{sel}}&=\frac{1}{M}
    \sum_{m=1}^{M}\widetilde{v}_{jm},\\
    C(S)&=\frac{1}{k}\sum_{j\in S}c_j^{\mathrm{sel}},
\end{aligned}
\label{eq:selector_consensus}
\end{equation}

where $\epsilon>0$ prevents division by zero. All relevance scores are estimated exclusively from training data. The consensus term represents aggregated support from complementary feature selectors rather than explicit agreement among their rankings.

\textbf{Modality-aware acquisition burden.} Let $\mathcal{M}$ denote the available sensing modalities, $a_{mj}\in\{0,1\}$ indicate whether feature $j$ requires modality $m$, and $w_m\geq0$ represent its relative acquisition cost. Modality activation and normalized acquisition burden are defined as

\begin{equation}
\begin{aligned}
    u_m(S)&=\mathbb{I}\left(\sum_{j\in S}a_{mj}>0\right),\\
    B(S)&=
    \frac{\sum_{m\in\mathcal{M}}w_mu_m(S)}
    {\sum_{m\in\mathcal{M}}w_m},
\end{aligned}
\label{eq:acquisition_burden}
\end{equation}

where $\sum_m w_m>0$. Equal modality weights provide an initial approximation when experimentally measured acquisition costs are unavailable. This formulation accounts for shared sensing dependencies, such as heart-rate and BVP attributes originating from the same PPG subsystem. Consequently, $B(S)$ represents a structural acquisition-burden proxy rather than a direct measurement of hardware cost or energy consumption.


\subsection{Quantum-Inspired Exact-Budget Optimization}

The proposed optimization mechanism represents each feature-selection decision through a quantum-inspired probability amplitude \cite{han2002quantum}:

\begin{equation}
\begin{aligned}
    |\psi_j^{(t)}\rangle&=
    \cos(\theta_j^{(t)})|0\rangle+
    \sin(\theta_j^{(t)})|1\rangle,\\
    p_j^{(t)}&=\sin^2(\theta_j^{(t)}),
\end{aligned}
\label{eq:quantum_inspired_state}
\end{equation}

where $\theta_j^{(t)}\in[0,\pi/2]$ denotes the angular search parameter and $p_j^{(t)}$ is the underlying Bernoulli parameter at iteration $t$. The representation is implemented using classical numerical operations.

\textbf{Relevance-guided initialization.} The initial search state combines normalized mutual-information relevance $\widetilde{I}_j$ and selector consensus $c_j^{\mathrm{sel}}$:

\begin{equation}
\begin{aligned}
    q_j&=\omega\widetilde{I}_j+
    (1-\omega)c_j^{\mathrm{sel}},\\
    p_j^{(0)}&=\epsilon_p+(1-2\epsilon_p)q_j,\\
    \theta_j^{(0)}&=\arcsin\sqrt{p_j^{(0)}},
\end{aligned}
\label{eq:initialization}
\end{equation}

where $\omega\in[0,1]$ balances relevance and consensus, while $0<\epsilon_p<0.5$ preserves nonzero exploration probabilities.

\textbf{Exact-budget conditional sampling.} Independent Bernoulli sampling does not necessarily satisfy the exact feature-budget constraint. Candidate generation is therefore conditioned on the feasible space $\Omega_k$ defined in Eq.~\eqref{eq:feasible_space}:

\begin{equation}
    P_t(\mathbf{z}\mid\Omega_k)=
    \frac{\prod_{j=1}^{d}
    (p_j^{(t)})^{z_j}(1-p_j^{(t)})^{1-z_j}}
    {Z_k^{(t)}},
    \label{eq:conditional_sampling}
\end{equation}

where $\mathbf{z}\in\Omega_k$, and $Z_k^{(t)}$ denotes the normalization constant over all feasible masks. Conditioning ensures that every generated candidate satisfies $\sum_jz_j=k$.

To avoid exhaustive enumeration, let $F_t(j,b)$ denote the probability of selecting exactly $b$ features from the first $j$ Bernoulli variables. The forward dynamic-programming recurrence is

\begin{equation}
\begin{aligned}
    F_t(j,b)={}&(1-p_j^{(t)})F_t(j-1,b)\\
    &+p_j^{(t)}F_t(j-1,b-1),
\end{aligned}
\label{eq:sampling_dp}
\end{equation}

with $F_t(0,b)=\mathbb{I}(b=0)$ and zero probability for infeasible cardinalities. The normalization constant is $Z_k^{(t)}=F_t(d,k)$.

Starting from $j=d$ and remaining budget $b=k$, the conditional inclusion probability is

\begin{equation}
    P_t(z_j=1\mid j,b)=
    \frac{p_j^{(t)}F_t(j-1,b-1)}
    {F_t(j,b)},
    \label{eq:conditional_inclusion}
\end{equation}

for feasible states with positive denominator. Following each inclusion decision, the remaining budget is updated as $b\leftarrow b-z_j$. The forward table is constructed once per iteration and reused for population sampling, generating exactly $k$ selected features without post-sampling repair.

\textbf{Elite-guided search-state updating.} At iteration $t$, a population of $P$ feasible masks is generated and evaluated using Eq.~\eqref{eq:integrated_reliability}. The $P_e$ lowest-energy candidate instances form the elite population $\mathcal{A}^{(t)}$. Their empirical inclusion frequencies are

\begin{equation}
    \overline{z}_j^{(t)}=
    \frac{1}{P_e}
    \sum_{\mathbf{z}\in\mathcal{A}^{(t)}}z_j.
    \label{eq:elite_inclusion}
\end{equation}

Because cardinality conditioning introduces dependencies among feature-selection decisions, $p_j^{(t)}$ is not generally equal to the actual marginal inclusion probability. Using the forward table $F_t$ and a corresponding backward table $G_t$, the conditioned marginal is computed as

\begin{equation}
    \mu_j^{(t)}=
    \frac{p_j^{(t)}
    \sum_{b=0}^{k-1}
    F_t(j-1,b)G_t(j+1,k-1-b)}
    {F_t(d,k)},
    \label{eq:conditioned_marginal}
\end{equation}

where $G_t(j,b)$ denotes the probability of selecting exactly $b$ features from positions $j$ through $d$, with boundary condition $G_t(d+1,b)=\mathbb{I}(b=0)$.

The angular search state is subsequently updated as

\begin{equation}
\begin{aligned}
    \theta_j^{(t+1)}&=
    \operatorname{clip}\left[
    \theta_j^{(t)}+
    \nu_t(\overline{z}_j^{(t)}-\mu_j^{(t)}),
    \theta_{\min},\theta_{\max}
    \right],\\
    p_j^{(t+1)}&=\sin^2(\theta_j^{(t+1)}),
\end{aligned}
\label{eq:quantum_state_update}
\end{equation}

where $\nu_t>0$ denotes the update rate, $\theta_{\min}=\arcsin\sqrt{\epsilon_p}$, and $\theta_{\max}=\arcsin\sqrt{1-\epsilon_p}$. The update rate decreases linearly from $\nu_{\max}$ to $\nu_{\min}$ over the prescribed iterations. This elite-guided heuristic adjusts feature-selection probabilities according to the difference between elite frequencies and conditioned marginals while preserving exploration.

The best evaluated subset is retained as

\begin{equation}
    \hat{S}_{\mathrm{CGM}}=
    \arg\min_{S\in\mathcal{S}_{\mathrm{visited}}}
    \mathcal{E}_{\mathrm{CGM}}(S),
    \label{eq:best_quantum_subset}
\end{equation}

where $\mathcal{S}_{\mathrm{visited}}$ denotes the unique evaluated subsets. The search terminates when the iteration limit or candidate-evaluation budget is reached. Repeated candidate scores are cached under an unchanged data partition, objective, model configuration, and evaluation seed.

\begin{algorithm}[!h]
\caption{Reliability-Aware Quantum-Inspired Feature Selection (QIFSXAI-CGM)}
\label{alg:qifsxai_cgm}
\small
\begin{algorithmic}[1]
\Require Training and validation data; feature budget $k$; population and elite sizes $P,P_e$; iteration and evaluation limits $T,Q_{\max}$; objective weights and search parameters
\Ensure Selected feature subset $\hat{S}_{\mathrm{CGM}}$
\State Compute training-based relevance, consensus, correlations, and modality mapping
\State Fit dummy regressor and compute $L_{\mathrm{ref}}$
\State Initialize search states using Eq.~\eqref{eq:initialization}
\State Initialize empty cache $\mathcal{C}$, $E^{*}\gets\infty$, $Q\gets0$, and $\hat{S}_{\mathrm{CGM}}\gets\varnothing$
\For{$t=0$ to $T-1$}
    \State Construct dynamic-programming tables $F_t,G_t$
    \State Sample $P$ exact-$k$ masks using Eq.~\eqref{eq:conditional_inclusion}
    \ForAll{sampled candidate subsets $S$}
        \If{$S\notin\mathcal{C}$}
            \If{$Q\geq Q_{\max}$}
                \State \Return $\hat{S}_{\mathrm{CGM}}$
            \EndIf
            \State Evaluate and cache $\mathcal{E}_{\mathrm{CGM}}(S)$
            \State $Q\gets Q+1$
        \EndIf
        \If{$\mathcal{C}[S]<E^{*}$}
            \State $E^{*}\gets\mathcal{C}[S]$; $\hat{S}_{\mathrm{CGM}}\gets S$
        \EndIf
    \EndFor
    \If{$Q\geq Q_{\max}$}
        \State \Return $\hat{S}_{\mathrm{CGM}}$
    \EndIf
    \State Select $P_e$ lowest-energy candidate instances
    \State Compute elite frequencies and conditioned marginals
    \State Update search states using Eq.~\eqref{eq:quantum_state_update}
\EndFor
\State \Return $\hat{S}_{\mathrm{CGM}}$
\end{algorithmic}
\end{algorithm}

Algorithm~\ref{alg:qifsxai_cgm} summarizes the proposed optimization procedure. Candidate evaluation involves fitting the downstream regression model using the selected features, generating validation predictions, and computing the integrated energy. Repeated sampled masks remain eligible for elite selection, while cached objective values prevent unnecessary model refitting. Equal-energy candidates are ranked using a deterministic tie-breaking rule.

The selected feature subset is subsequently frozen and evaluated through the complementary glucose regression and glycemic classification tasks defined in Eq.~\eqref{eq:prediction_tasks}. All feature-selection and configuration decisions are restricted to development data.


\subsection{Computational Complexity and Optimization Boundaries}

The forward and backward dynamic-programming tables and conditioned marginal probabilities require $\mathcal{O}(dk)$ computational time per iteration, while generating $P$ feasible masks requires $\mathcal{O}(Pd)$ operations. Elite ranking requires $\mathcal{O}(P\log P)$ time. Given $Q$ unique evaluated subsets and downstream model-fitting and prediction cost $C_{\mathrm{model}}$, the overall search complexity is approximately

\begin{equation}
\begin{aligned}
    \mathcal{O}\big(
    &T(dk+Pd+P\log P)\\
    &+Q(C_{\mathrm{model}}+N_{\mathrm{val}}
    +k^2+k|\mathcal{M}|)
    \big),
\end{aligned}
\label{eq:computational_complexity}
\end{equation}

where $Q\leq\min\{TP,Q_{\max},\binom{d}{k}\}$, and one-time preprocessing and feature-ranking costs are excluded. Repeated downstream model evaluations are expected to dominate computational expenditure.

Although binary feature selection admits quadratic unconstrained binary optimization (QUBO) representations for certain structural objectives \cite{mucke2023feature}, the complete QIFSXAI-CGM wrapper objective is not generally quadratic because it incorporates downstream model fitting and range-dependent prediction errors. The reduced QUBO and QAOA-style solver analyses \cite{farhi2014quantum} are therefore treated as supplementary experiments rather than direct optimization of the integrated objective.

The proposed search uses classical computational operations, and its angular parameterization does not imply quantum computational advantage or guaranteed global optimality. Its effectiveness must be established through matched-objective comparisons against conventional optimizers using predictive performance, objective quality, runtime, and candidate-evaluation efficiency.


\section{Experimental Setup}
\label{sec:experiments}

\subsection{Evaluation Protocol and Implementation}

The primary preliminary evaluation uses 6,993 PhysioCGM-derived records partitioned into training (4,752), validation (1,140), and held-out test (1,101) sets with mutually exclusive recorded-group identifiers. Because these identifiers have not been authenticated against the original participant identities, the evaluation establishes recorded-group separation rather than participant-independent generalization. Synthetic optical and pooled benchmark experiments are treated as supplementary analyses.

Data-dependent preprocessing, including missing-value handling, feature relevance estimation, correlation analysis, and selector consensus, is restricted to the training partition. Candidate subsets and model configurations are evaluated using validation data, while the held-out partition is reserved for performance assessment. Subsequent experiments using the same held-out partition are considered retrospective comparisons because its results have informed methodological development.

Extremely Randomized Trees (ExtraTrees) serves as the primary regression model. Direct five-state classification employs a separate class-weighted ExtraTrees classifier using the same selected features. Within matched feature-selection comparisons, data partitions, downstream model configurations, feature budgets, and candidate-evaluation seeds are held constant.

For extended validation, nested leave-one-subject-out (LOSO) evaluation is proposed using authenticated participant identifiers. All preprocessing, feature selection, and hyperparameter tuning are restricted to the development participants within each outer fold. Both observation-weighted and participant-weighted performance will be reported to account for unequal recording lengths.

\subsection{Comparative Methods and Ablation Settings}

The preliminary evaluation compares random exact-$k$ selection, absolute-correlation ranking, mutual-information ranking, QIFSXAI-REG, RA-LS, and the full-feature reference model. Additional comparisons with minimum-redundancy maximum-relevance (mRMR), recursive feature elimination (RFE), and sequential feature selection are proposed to strengthen the conventional baselines.

To isolate the contribution of the quantum-inspired search mechanism, the integrated objective will additionally be evaluated using random search, local search, simulated annealing, genetic algorithms, and a classical estimation-of-distribution optimizer. These methods will operate under matched feature budgets, objective definitions, and comparable unique candidate-evaluation limits.

The preliminary configuration uses $d=27$, $k=10$, and $\lambda=0.30$ for RA-LS. Table~\ref{tab:experimental_config} summarizes the initial integrated QIFSXAI-CGM configuration. The inherited objective coefficients and newly introduced search parameters represent development settings rather than experimentally established optima.

\begin{table}[t]
\centering
\caption{Reference configuration for QIFSXAI-CGM. Newly introduced parameters require development-stage validation.}
\label{tab:experimental_config}
\small
\begin{tabular}{lc}
\hline
\textbf{Parameter} & \textbf{Value}\\
\hline
Candidate features ($d$) & 27\\
Feature budget ($k$) & 10\\
Objective weights $(\alpha,\beta,\gamma,\delta,\eta)$ & $(1,.30,.18,.10,.10)$\\
Population and elite sizes $(P,P_e)$ & $(30,6)$\\
Maximum iterations ($T$) & 50\\
Unique evaluation budget ($Q_{\max}$) & 1,000\\
Initialization coefficient ($\omega$) & 0.50\\
Exploration bound ($\epsilon_p$) & 0.01\\
Update rates $(\nu_{\max},\nu_{\min})$ & $(0.10,0.01)$\\
\hline
\end{tabular}
\end{table}

The controlled ablation design in Table~\ref{tab:ablation_configurations} separates the effects of worst-range predictive risk, structural feature-selection criteria, and search mechanisms. All matched configurations retain identical preprocessing, downstream models, feature budgets, and evaluation conditions.

\begin{table}[!h]
\centering
\caption{Controlled ablation configurations for evaluating individual contributions to QIFSXAI-CGM. QI denotes quantum-inspired search and LS denotes local search.}
\label{tab:ablation_configurations}
\small
\begin{tabular}{c l c c c c c c}
\hline
\textbf{ID} & \textbf{Configuration} & \textbf{Search} &
$\boldsymbol{\alpha}$ & $\boldsymbol{\beta}$ &
$\boldsymbol{\gamma}$ & $\boldsymbol{\delta}$ &
$\boldsymbol{\eta}$\\
\hline
A1 & Mutual-information top-$k$ & Filter & -- & -- & -- & -- & --\\
A2 & Global-error local search & LS & 1 & 0 & 0 & 0 & 0\\
A3 & Reliability-aware local search & LS & 1 & .30 & 0 & 0 & 0\\
A4 & Global-error probabilistic search & QI & 1 & 0 & 0 & 0 & 0\\
A5 & Range-aware probabilistic search & QI & 1 & .30 & 0 & 0 & 0\\
A6 & Matched QIFSXAI-REG objective & QI & 1 & 0 & .18 & .10 & .10\\
A7 & Without redundancy & QI & 1 & .30 & 0 & .10 & .10\\
A8 & Without consensus & QI & 1 & .30 & .18 & 0 & .10\\
A9 & Without acquisition burden & QI & 1 & .30 & .18 & .10 & 0\\
A10 & Complete QIFSXAI-CGM & QI & 1 & .30 & .18 & .10 & .10\\
\hline
\end{tabular}
\end{table}

Comparisons between A2--A3, A4--A5, and A6--A10 isolate the reliability term, while A7--A9 assess individual structural components relative to A10. Comparisons between A2--A4 and A3--A5 investigate the influence of the search mechanism. The matched A6 configuration is distinguished from the historical QIFSXAI-REG implementation whenever their structural definitions or search procedures differ.

Sensitivity analysis will examine feature budgets $k\in\{4,6,8,10,15,20\}$, subject to the available feature dimensionality, and reliability weights $\beta\in\{0,0.05,0.10,0.20,0.30,0.50,0.75,1.00\}$. Configuration selection will use a common development-stage accuracy--reliability criterion rather than comparing differently weighted objective values directly. Additional model-transfer experiments will investigate dependence on the downstream regression algorithm.


\subsection{Evaluation Metrics}

Regression performance is evaluated using MAE, RMSE, the coefficient of determination ($R^2$), and mean absolute relative difference (MARD). Range-dependent predictive performance is characterized using reference-state-specific MAE, worst-range MAE (WRMAE), macro-averaged range MAE (MacroMAE), and the range-error gap (REG):

\begin{equation}
\begin{aligned}
    \mathrm{WRMAE}&=\max_{r\in\mathcal{R}_{\mathrm{eval}}}\mathrm{MAE}_r,\\
    \mathrm{MacroMAE}&=
    \frac{1}{|\mathcal{R}_{\mathrm{eval}}|}
    \sum_{r\in\mathcal{R}_{\mathrm{eval}}}\mathrm{MAE}_r,\\
    \mathrm{REG}&=
    \max_{r\in\mathcal{R}_{\mathrm{eval}}}\mathrm{MAE}_r-
    \min_{r\in\mathcal{R}_{\mathrm{eval}}}\mathrm{MAE}_r,
\end{aligned}
\label{eq:range_metrics}
\end{equation}

where $\mathcal{R}_{\mathrm{eval}}$ denotes the glycemic states represented in the evaluation partition. State-specific errors are calculated using the reference glucose concentrations, with corresponding sample counts reported to contextualize rare-state performance. Missing states are treated as undefined rather than assigned zero error.

Classification performance is evaluated using Macro-F1, balanced accuracy, quadratic-weighted kappa (QWK), overall accuracy, weighted F1, per-state recall, and confusion matrices. Because glycemic states are ordered, QWK provides complementary information concerning ordinal disagreement.

To characterize prediction compression, reference and predicted glycemic-range proportions are compared using the percentage of observations assigned to each state. These quantities describe record-based predictive behavior and are not interpreted as validated clinical TIR, TBR, TAR, or ambulatory glucose profile measurements \cite{ada2026glycemic,battelino2019targets}.

\subsection{Statistical and Robustness Analysis}

Statistical uncertainty in the preliminary MAE comparison between RA-LS and QIFSXAI-REG is assessed using paired recorded-group cluster bootstrap resampling. Both methods are evaluated on identical resampled groups, and the paired difference is defined as $\Delta\mathrm{MAE}=\mathrm{MAE}_{\mathrm{RA\text{-}LS}}-\mathrm{MAE}_{\mathrm{QIFSXAI\text{-}REG}}$. Percentile-based 95\% intervals characterize uncertainty conditional on the observed benchmark and recorded-group structure.

Robustness is examined through five non-nested GroupShuffleSplit repetitions. Feature-selection stability is assessed using selection frequencies, while permutation importance provides complementary evidence of model-dependent predictive associations. These analyses do not establish participant-level independence, glucose specificity, or physiological causality.

The extended evaluation will investigate participant-level paired differences, subset and modality stability, sensor-noise sensitivity, missing-modality perturbations, and uncertainty across stochastic optimization runs. Computational performance will be assessed using runtime, unique candidate-evaluation counts, convergence behavior, and best encountered objective values under matched computational conditions.

The reduced-scale QUBO solver audit is treated as supplementary evidence concerning constrained combinatorial optimization rather than direct validation of the integrated QIFSXAI-CGM objective. Detailed parameter settings, optimization procedures, extended evaluation protocols, and reproducibility requirements are reserved for the supplementary material.


\section{Results}
\label{sec:results}

The preliminary experiments evaluate QIFSXAI-REG and RA-LS across aggregate glucose estimation, range-dependent predictive reliability, glycemic state classification, and feature-selection stability. These results provide empirical motivation for the integrated QIFSXAI-CGM formulation but do not establish its optimization performance.

\subsection{Overall and Range-Specific Glucose Estimation}

Source-specific experiments reveal substantial differences in predictive performance. The Nature-labeled synthetic optical, PhysioCGM-derived wearable, and pooled canonical benchmarks achieve MAEs of 0.94, 20.83, and 15.76~mg/dL, respectively. The exceptionally low synthetic optical error requires cautious interpretation because it may reflect relationships introduced during data generation rather than authentic optical glucose measurements. Consequently, the PhysioCGM-derived setting serves as the primary evaluation benchmark, with detailed source-specific results provided in the supplementary material.

\begin{table}[!h]
\centering
\caption{Preliminary recorded-group-held-out glucose estimation performance. MAE, RMSE, and WRMAE are expressed in mg/dL. Lower values are preferable except for $R^2$.}
\label{tab:main-reg}
\small
\begin{tabular}{lcccccc}
\hline
\textbf{Method} & $\boldsymbol{k}$ & \textbf{MAE} & \textbf{RMSE} & $\boldsymbol{R^2}$ & \textbf{MARD (\%)} & \textbf{WRMAE}\\
\hline
RA-LS & 10 & \textbf{20.05} & \textbf{28.89} & \textbf{0.681} & \textbf{17.65} & \textbf{51.81}\\
Mutual information & 10 & 21.12 & 30.27 & 0.650 & 18.35 & 54.86\\
Full feature set & 27 & 22.09 & 30.85 & 0.637 & 19.66 & 59.61\\
Absolute correlation & 10 & 22.58 & 32.10 & 0.607 & 20.20 & 66.99\\
QIFSXAI-REG & 10 & 23.31 & 31.50 & 0.621 & 20.26 & 65.36\\
Random exact-$k$ & 10 & 26.00 & 35.30 & 0.524 & 23.36 & 74.06\\
\hline
\end{tabular}
\end{table}

As reported in Table~\ref{tab:main-reg}, RA-LS achieves the lowest observed MAE of 20.05~mg/dL, representing reductions of 14.0\%, 5.1\%, and 9.2\% relative to QIFSXAI-REG, mutual-information selection, and the full-feature model, respectively. Compared with QIFSXAI-REG, RMSE decreases from 31.50 to 28.89~mg/dL, while $R^2$ increases from 0.621 to 0.681. These improvements are obtained while retaining only ten of the 27 candidate features.

\begin{table}[!h]
\centering
\caption{Range-specific regression performance and direct classification recall on the held-out PhysioCGM-derived benchmark. MAE values are expressed in mg/dL.}
\label{tab:range-errors}
\small
\begin{tabular}{lccccc}
\hline
\textbf{Glycemic State} & \textbf{Support} & \textbf{QIFSXAI-REG MAE} & \textbf{RA-LS MAE} & \textbf{Reduction (\%)} & \textbf{Direct Recall}\\
\hline
Level-2 hypoglycemia & 25 & 44.12 & 38.55 & 12.6 & 0.640\\
Level-1 hypoglycemia & 47 & 37.80 & 33.79 & 10.6 & 0.447\\
Target range & 823 & 16.95 & 15.04 & 11.3 & 0.953\\
Level-1 hyperglycemia & 188 & 40.71 & 33.04 & 18.8 & 0.777\\
Level-2 hyperglycemia & 18 & 65.36 & 51.81 & 20.7 & 0.722\\
\hline
MacroMAE & -- & 40.99 & 34.45 & 16.0 & --\\
WRMAE & -- & 65.36 & 51.81 & 20.7 & --\\
Range-error gap & -- & 48.41 & 36.77 & 24.0 & --\\
\hline
\end{tabular}
\end{table}

Table~\ref{tab:range-errors} shows lower observed RA-LS prediction errors across all five glycemic states. The largest relative improvement occurs in level-2 hyperglycemia, where MAE decreases from 65.36 to 51.81~mg/dL. MacroMAE and the range-error gap decrease by 16.0\% and 24.0\%, respectively, indicating that the observed improvement extends beyond the dominant target range. Nevertheless, substantial absolute errors persist at glycemic extremes, where the small number of observations limits the precision of range-specific estimates.

Because RA-LS and QIFSXAI-REG differ in both their objectives and search mechanisms, these findings motivate range-aware feature selection without isolating the contribution of the worst-range penalty.

\subsection{Glycemic State Classification}

Table~\ref{tab:states} compares glycemic states derived from continuous regression predictions with direct five-class classification using the same selected features.

\begin{table}[!h]
\centering
\caption{Five-state glycemic classification performance. BA denotes balanced accuracy, and QWK denotes quadratic-weighted kappa.}
\label{tab:states}
\small
\begin{tabular}{llccccc}
\hline
\textbf{Prediction Task} & \textbf{Feature Configuration} & \textbf{Macro-F1} & \textbf{BA} & \textbf{QWK} & \textbf{Accuracy} & \textbf{Weighted F1}\\
\hline
Regression-derived & QIFSXAI-REG & 0.311 & 0.294 & 0.386 & 0.812 & 0.764\\
Regression-derived & Full feature set & 0.341 & 0.316 & 0.422 & 0.822 & 0.778\\
Regression-derived & RA-LS & \textbf{0.371} & \textbf{0.342} & \textbf{0.485} & \textbf{0.833} & \textbf{0.794}\\
\hline
Direct classification & QIFSXAI-REG features & 0.671 & 0.627 & 0.697 & 0.864 & 0.855\\
Direct classification & Full feature set & 0.681 & 0.597 & 0.709 & 0.876 & 0.864\\
Direct classification & RA-LS features & \textbf{0.734} & \textbf{0.708} & \textbf{0.777} & \textbf{0.890} & \textbf{0.887}\\
\hline
\end{tabular}
\end{table}

For regression-derived states, RA-LS improves Macro-F1 from 0.311 to 0.371 and QWK from 0.386 to 0.485 relative to QIFSXAI-REG. Direct classification using the RA-LS-selected features achieves substantially stronger state discrimination, with Macro-F1, balanced accuracy, and QWK of 0.734, 0.708, and 0.777, respectively. Nevertheless, level-1 hypoglycemia remains challenging, with a direct classification recall of 0.447 (Table~\ref{tab:range-errors}).

\begin{figure}[t]
    \centering
    \includegraphics[width=\linewidth]{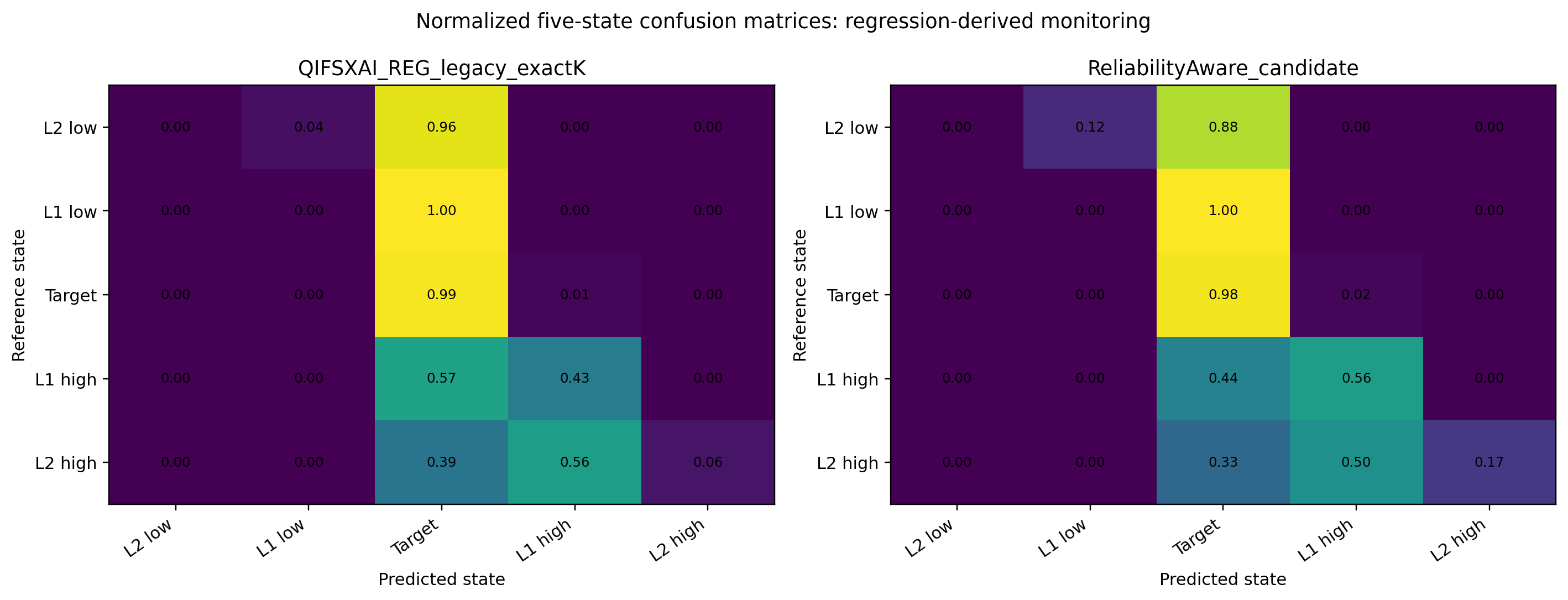}
    \caption{Regression-derived glycemic state confusion matrices for QIFSXAI-REG and RA-LS. Despite improved hyperglycemic state recognition, hypoglycemia remains poorly represented.}
    \label{fig:confusion}
\end{figure}

The confusion matrices in Fig.~\ref{fig:confusion} reveal persistent prediction compression toward the target glucose range. In particular, the RA-LS regression model produces no predictions below 54~mg/dL, resulting in zero regression-derived recall for level-2 hypoglycemia.

\begin{figure}[t]
    \centering
    \includegraphics[width=0.8\linewidth]{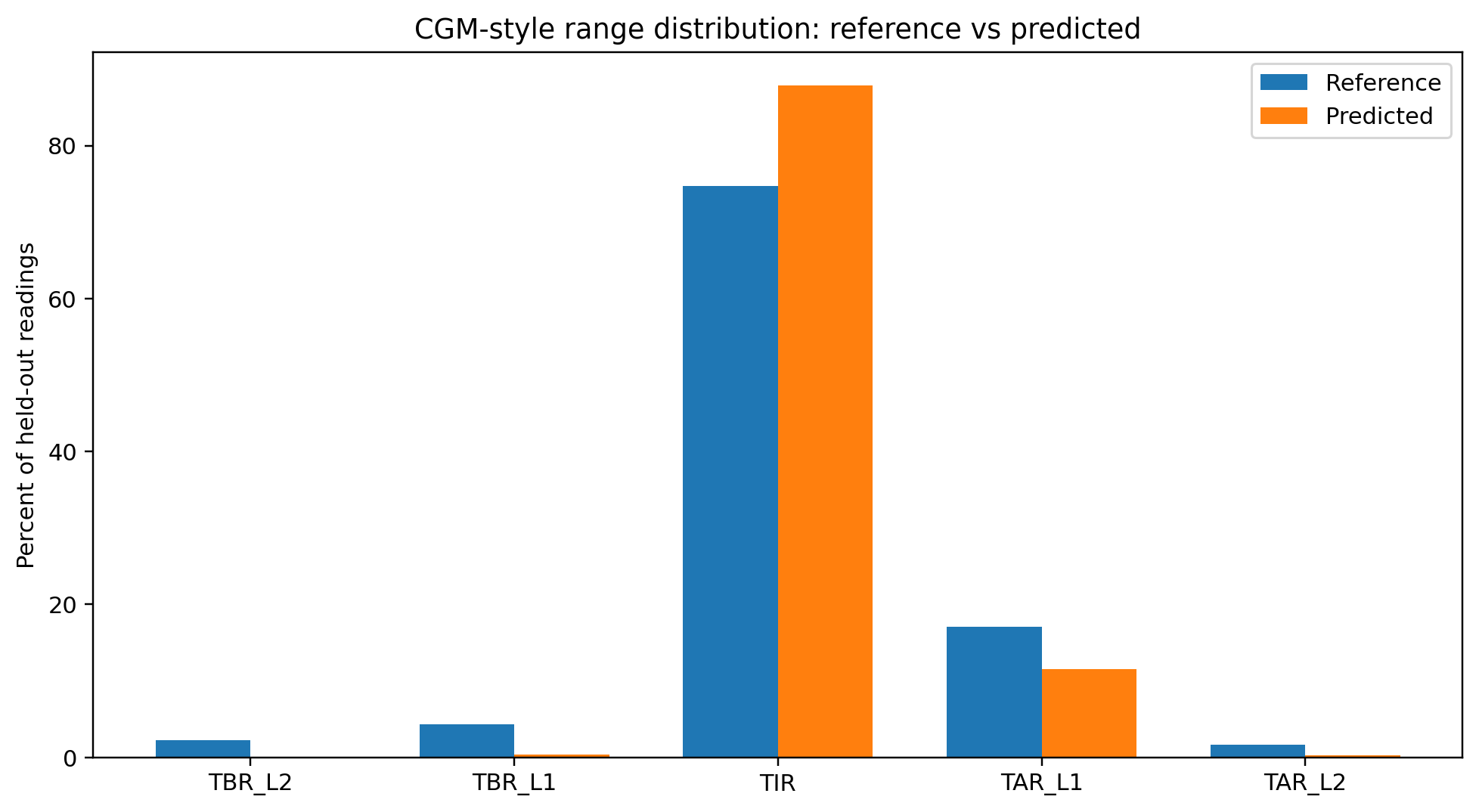}
    \caption{Reference and predicted record-based glycemic range proportions. RA-LS regression overrepresents the target range and underrepresents glycemic extremes.}
    \label{fig:cgm-range}
\end{figure}

As shown in Fig.~\ref{fig:cgm-range}, the predicted target-range proportion increases from the reference value of 74.75\% to 87.83\%, an overrepresentation of 13.08 percentage points. Level-1 hypoglycemia decreases from 4.27\% to 0.36\%, while both hyperglycemic states are underrepresented. The total variation distance between the reference and predicted state distributions is approximately 0.131. These findings demonstrate that lower numerical prediction error does not necessarily translate into accurate recognition of glycemic excursions. The reported proportions are record-based diagnostics rather than validated clinical time-in-range measurements.

\subsection{Feature Stability and Physiological Interpretation}

The ten-feature RA-LS subset predominantly comprises attributes derived from native wearable physiological modalities. Table~\ref{tab:selected_features} summarizes the selected attributes and their reported selection frequencies across training-group perturbations.

\begin{table}[t]
\centering
\caption{RA-LS-selected physiological features and their reported selection frequencies.}
\label{tab:selected_features}
\small
\begin{tabular}{l l c}
\hline
\textbf{Modality} & \textbf{Attribute} & \textbf{Frequency (\%)}\\
\hline
EDA & Mean & 100\\
EDA & Minimum & 100\\
EDA & Maximum & 100\\
Wrist temperature & Mean & 100\\
Wrist temperature & Minimum & 80\\
Wrist temperature & Maximum & 80\\
Movement & Mean & 100\\
Movement & Peak & 100\\
BVP & Minimum & 80\\
Heart rate & Minimum & --\\
\hline
\end{tabular}
\end{table}

Six selected features exhibit 100\% selection frequency, while wrist-temperature minimum and maximum and BVP minimum exhibit 80\% frequency. No non-native red/NIR optical attributes are retained, consistent with the original PhysioCGM measurement protocol.

The earlier PhysioCGM permutation-importance analysis provides complementary evidence of model dependence on wrist temperature, EDA, and movement-related attributes. Permuting wrist-temperature maximum and mean increases MAE by 6.29 and 6.12~mg/dL, respectively, while minimum skin conductance produces an increase of 6.00~mg/dL. Detailed importance and stability results are provided in the supplementary material.

These findings identify recurrent wearable physiological associations rather than independently validated glucose-specific biomarkers. The ten selected attributes also do not necessarily correspond to ten physical sensors or a proportional reduction in acquisition burden.

\subsection{Statistical Uncertainty and Robustness}

The paired bootstrap analysis across 37 held-out recorded groups yields a median MAE difference of $-3.27$~mg/dL between RA-LS and QIFSXAI-REG, with a 95\% percentile interval of $[-3.87,-2.65]$~mg/dL. This interval favors RA-LS under the specified recorded-group resampling procedure but does not establish participant-level population uncertainty or statistical superiority over the mutual-information baseline.

\begin{table}[t]
\centering
\caption{Regression performance across five non-nested recorded-group sensitivity splits. Variability values are retained as originally reported.}
\label{tab:group_sensitivity_results}
\small
\begin{tabular}{lcc}
\hline
\textbf{Method} & \textbf{MAE (mg/dL)} & $\boldsymbol{R^2}$\\
\hline
RA-LS & $\mathbf{20.79\pm0.52}$ & \textbf{0.656}\\
Mutual information & $21.89\pm0.61$ & 0.622\\
Full feature set & $23.09\pm0.58$ & 0.605\\
QIFSXAI-REG & $24.52\pm0.51$ & 0.566\\
\hline
\end{tabular}
\end{table}

Across five non-nested recorded-group sensitivity splits, RA-LS maintains the lowest reported mean MAE among the evaluated configurations (Table~\ref{tab:group_sensitivity_results}). This ranking is consistent with the fixed held-out benchmark, although repeated partitions of the same underlying cohort do not establish external generalization.

The supplementary reduced-scale QUBO audit considers eight candidate features under a four-feature budget. Simulated annealing recovers the exact classical optimum, whereas the depth-two QAOA-style simulation produces an energy gap of 0.0314. These results concern an auxiliary structural objective and do not establish quantum optimization advantage for the complete reliability-aware wrapper problem.



\section{Discussion}
\label{sec:discussion}

\subsection{Principal Findings and Methodological Implications}

The preliminary findings suggest that feature utility in glucose estimation depends not only on aggregate predictive accuracy but also on performance across clinically meaningful glycemic ranges. Compared with QIFSXAI-REG, RA-LS reduces aggregate MAE by 14.0\% and worst-range MAE by 20.7\% under the same ten-feature budget. The improvement over the full-feature model further suggests that retaining all available predictors does not necessarily provide better predictive performance. However, the smaller improvement over mutual-information selection (5.1\%) warrants further investigation against stronger conventional baselines.

These findings support incorporating range-dependent predictive risk into feature selection, complementing existing research on imbalanced regression and worst-group optimization \cite{yang2021delving,sagawa2020distributionally}. Nevertheless, RA-LS and QIFSXAI-REG differ in both their objectives and search mechanisms, preventing attribution of the observed improvements exclusively to the worst-range penalty. The integrated QIFSXAI-CGM formulation provides a basis for isolating these contributions through controlled ablation and matched-objective optimizer comparisons.

An important finding is that improved numerical glucose estimation does not necessarily translate into reliable glycemic state recognition. Despite lower aggregate and range-specific errors, regression predictions remain concentrated within the target range and fail to recognize level-2 hypoglycemia. Direct classification achieves substantially stronger state discrimination using the same selected features, suggesting that regression and classification exploit the physiological representation differently. Their complementary evaluation is therefore valuable, although neither task independently establishes clinical monitoring reliability.

\subsection{Physiological Interpretation and Measurement Provenance}

The repeated selection of EDA, wrist temperature, movement, BVP, and heart-rate attributes suggests that several wearable physiological modalities retain predictive utility under changes in recorded-group composition. These signals capture aspects of autonomic activity, peripheral circulation, thermoregulation, and physical activity that may accompany glucose variation. However, they are also influenced by behavioral, environmental, and individual physiological factors. Their predictive importance should therefore be interpreted as statistical association rather than evidence of glucose-specific biomarkers or causal physiological mechanisms.

The absence of non-native optical attributes in the selected subset is consistent with the original PhysioCGM acquisition protocol \cite{quamer2025physiocgm}. In contrast, the exceptionally low errors obtained from synthetic optical observations may partly reflect relationships introduced during dataset construction. These findings emphasize the importance of distinguishing feature availability from authentic measurement provenance. They do not establish that optical sensing lacks predictive value; rather, its incremental contribution requires independently acquired and synchronized optical and reference glucose measurements.

Similarly, the 63.0\% reduction in feature count represents computational compactness rather than an experimentally demonstrated reduction in physical sensing requirements. The proposed modality-aware burden criterion addresses this distinction at the optimization level, although its practical value requires hardware-specific acquisition and energy measurements.

\subsection{Limitations and Future Directions}

Several limitations constrain the interpretation of the current findings. First, the merged benchmark combines heterogeneous recorded and synthetic attributes, and excluding identified target-derived predictors does not eliminate all potential construction-related dependencies. Second, the original PhysioCGM dataset contains ten participants with type~1 diabetes, whereas the merged representation contains more recorded-group identifiers. Recorded-group separation and clustered resampling therefore do not establish participant-independent generalization. Furthermore, the limited representation of extreme glycemic states constrains the statistical precision of range-specific results.

Third, the existing held-out results have informed subsequent methodological development, making further evaluation on the same partition retrospective rather than independently confirmatory. The integrated QIFSXAI-CGM optimizer requires controlled experimental validation, including comparisons with closely related classical probabilistic search methods. Its angular representation and supplementary QUBO experiments do not establish quantum computational advantage.

Finally, this study concerns retrospective glucose estimation rather than validated continuous glucose monitoring. The reported glycemic-range proportions are record-based diagnostics, not clinically validated TIR, TBR, TAR, or ambulatory glucose profile measurements \cite{ada2026glycemic,battelino2019targets}. Persistent errors at glycemic extremes also preclude claims of suitability for treatment decisions or autonomous clinical alarms.

Future research should prioritize authenticated participant-independent evaluation. Building on our Raman--NIR digital-twin framework~\cite{rana2026comsol}, subsequent investigations should focus on the prospective acquisition of synchronized optical measurements, wearable physiological signals, and reference glucose concentrations. Controlled wearable-only, optical-only, and combined sensing experiments should determine the incremental contribution of authentic optical measurements. External-cohort validation, glucose error-grid analysis, calibrated predictive uncertainty, event-level glycemic assessment, and hardware-level acquisition measurements will be necessary to establish practical sensing utility.


\section{Conclusion}
\label{sec:conclusion}

This study introduces QIFSXAI-CGM, a reliability-aware quantum-inspired feature-selection framework integrating aggregate and worst-range predictive errors with feature redundancy, selector consensus, and modality-aware acquisition burden under an exact feature-budget constraint. Preliminary RA-LS experiments retain ten of 27 candidate features, reducing MAE and worst-range MAE by 14.0\% and 20.7\%, respectively, relative to QIFSXAI-REG. Direct five-state classification using the selected features achieves a Macro-F1 score of 0.734 and a quadratic-weighted kappa of 0.777.

Despite these improvements, persistent hypoglycemia underestimation demonstrates that numerical prediction accuracy alone is insufficient for reliable glycemic state recognition. The findings motivate incorporating range-dependent predictive risk into compact feature selection while emphasizing measurement provenance and physiological specificity. Future work will focus on validating the integrated optimizer, conducting authenticated participant-independent evaluation, and establishing the incremental predictive contribution of prospectively synchronized optical and wearable measurements. This study provides a methodological foundation for compact, range-sensitive glucose estimation without claiming clinical device accuracy or quantum computational advantage.

\bibliographystyle{unsrtnat}
\bibliography{references}  

\clearpage
\setcounter{page}{1}
\section*{Supplementary Material}

\setcounter{section}{0}
\setcounter{subsection}{0}
\setcounter{equation}{0}
\setcounter{figure}{0}
\setcounter{table}{0}
\setcounter{algorithm}{0}

\renewcommand{\thesection}{S\arabic{section}}
\renewcommand{\thesubsection}{\thesection.\arabic{subsection}}
\renewcommand{\theequation}{S\arabic{equation}}
\renewcommand{\thefigure}{S\arabic{figure}}
\renewcommand{\thetable}{S\arabic{table}}
\renewcommand{\thealgorithm}{S\arabic{algorithm}}

\ifdefined\theHsection
    \renewcommand{\theHsection}{supp.\arabic{section}}
\fi

\ifdefined\theHequation
    \renewcommand{\theHequation}{supp.\arabic{equation}}
\fi

\ifdefined\theHfigure
    \renewcommand{\theHfigure}{supp.\arabic{figure}}
\fi

\ifdefined\theHtable
    \renewcommand{\theHtable}{supp.\arabic{table}}
\fi

\ifdefined\theHalgorithm
    \renewcommand{\theHalgorithm}{supp.\arabic{algorithm}}
\fi

This supplementary material provides extended methodological details, mathematical derivations, experimental protocols, additional results, and reproducibility requirements supporting the QIFSXAI-CGM framework presented in the main manuscript. Preliminary empirical findings are distinguished from proposed experiments throughout the document.

\section{Dataset Provenance and Target-Integrity Audit}
\label{supp:dataset_provenance}

\subsection{Multimodal Benchmark Composition}

The benchmark used in this study integrates 15,720 measurement records from five underlying data sources, comprising approximately 56.1\% real-world sensor recordings and 43.9\% statistically modeled synthetic observations \cite{rahman2026multimodal}. The harmonized representation includes optical attributes, wearable physiological measurements, demographic information, reference glucose concentrations, and provenance metadata.

The optical feature space includes measurements represented at 660~nm and 940~nm and their derived wavelength ratio. Wearable physiological attributes include heart rate, blood volume pulse (BVP), electrodermal activity (EDA), skin conductance, wrist temperature, and movement-related statistical summaries.

The original benchmark was developed for binary glucose screening using a glucose-derived classification threshold of 126~mg/dL. In contrast, QIFSXAI-CGM considers the harmonized numerical glucose concentration as the primary regression target and derives five clinically meaningful glycemic states according to Eq.~\eqref{eq:states} of the main manuscript.

Because the benchmark integrates heterogeneous data sources, the availability of a feature in the merged representation does not necessarily establish that its corresponding sensing modality was directly measured. Source-specific measurement protocols, data-generation mechanisms, temporal alignment, and reference glucose definitions must therefore be considered when interpreting predictive performance.

\subsection{Source-Controlled Analytical Settings}

Three analytical settings are considered to distinguish predictive performance associated with different measurement-provenance conditions. Table~\ref{tab:supp_analytical_settings} summarizes their methodological roles and interpretation boundaries.

\begin{table}[!h]
\centering
\caption{Source-specific analytical settings and their interpretation boundaries.}
\label{tab:supp_analytical_settings}
\small
\begin{tabular}{p{0.15\textwidth}p{0.25\textwidth}p{0.25\textwidth}p{0.25\textwidth}}
\hline
\textbf{Analytical Setting} & \textbf{Measurement Provenance} & \textbf{Evaluation Purpose} & \textbf{Interpretation Boundary}\\
\hline
Nature-labeled optical subset &
Statistically modeled optical attributes &
Source-controlled feature-selection and regression analysis &
Does not establish authentic optical sensing accuracy\\

PhysioCGM-derived subset &
Recorded wearable physiological measurements and reference CGM data &
Primary reliability-aware feature-selection evaluation &
Recorded-group separation does not establish participant independence\\

Pooled canonical benchmark &
Heterogeneous recorded and synthetic attributes &
Exploratory cross-source predictive evaluation &
Does not establish simultaneous multimodal acquisition or external clinical generalization\\
\hline
\end{tabular}
\end{table}

\textbf{Source-controlled synthetic optical analysis.} The Nature-labeled optical observations are identified as synthetic within the benchmark metadata. Their evaluation investigates predictive relationships within the corresponding source construction. Exceptionally low regression errors in this setting may reflect statistical dependencies introduced during feature generation and should not be interpreted as evidence of authentic non-invasive optical glucose measurement.

\textbf{PhysioCGM-derived wearable analysis.} The original PhysioCGM dataset contains synchronized wearable physiological measurements and reference CGM observations collected from ten participants with type~1 diabetes for up to 17 days \cite{quamer2025physiocgm}. Native sensing modalities include ECG, PPG, EDA, skin temperature, and accelerometry. However, the original acquisition protocol does not include synchronized dual-wavelength optical glucose measurements at 660 and 940~nm. The PhysioCGM-derived subset therefore serves as the primary benchmark for investigating compact physiological feature selection.

\textbf{Pooled multimodal analysis.} The pooled canonical representation combines observations originating from heterogeneous acquisition and construction procedures. Its evaluation provides exploratory evidence concerning predictive behavior across the merged feature space but does not establish authentic simultaneous optical and physiological sensing or participant-independent clinical generalization.

\subsection{Measurement Provenance Representation}

Let the provenance-annotated benchmark be represented as

\begin{equation}
    \mathcal{D}_{\mathrm{prov}}=
    \{(\mathbf{x}_i,y_i,c_i,s_i,q_i,u_i,t_i)\}_{i=1}^{N},
    \label{eq:supp_provenance_dataset}
\end{equation}

where $\mathbf{x}_i$ denotes the candidate feature vector, $y_i$ denotes the harmonized reference glucose concentration, $c_i=g(y_i)$ denotes the corresponding glycemic state, $s_i$ identifies the underlying data source, $q_i$ denotes the recorded or synthetic provenance status, $u_i$ represents the recorded-group identifier, and $t_i$ denotes the associated timestamp when available.

The provenance variables describe the analytical structure of the dataset and are not treated as physiological predictors. Their primary roles are source-controlled partitioning, group-aware evaluation, measurement-authenticity assessment, and interpretation of potential construction-related dependencies.

For each source $s$ and candidate feature $j$, measurement availability may be represented using a provenance indicator

\begin{equation}
    A_{sj}=
    \begin{cases}
        1, & \text{feature is natively measured},\\
        0, & \text{feature is not natively measured},
    \end{cases}
    \label{eq:supp_native_availability}
\end{equation}

with unresolved measurement provenance recorded separately rather than automatically assigned to either category.

This proposed representation distinguishes native measurement availability from the presence of a numerical value in the harmonized feature matrix. A complete source--feature provenance mapping is required for the extended validation.

\subsection{Target Integrity and Leakage Prevention}

The primary regression target is the harmonized glucose concentration expressed in mg/dL. Let $\mathcal{F}_{\mathrm{all}}$ denote the complete attribute set and $\mathcal{F}_{\mathrm{excluded}}$ denote the identified target-derived, leakage-prone, and excluded metadata fields. The candidate predictor space is defined as

\begin{equation}
    \mathcal{F}_{\mathrm{candidate}}
    =\mathcal{F}_{\mathrm{all}}
    \setminus\mathcal{F}_{\mathrm{excluded}}.
    \label{eq:supp_candidate_features}
\end{equation}

Following the reported preliminary screening procedure, the PhysioCGM-derived experiment retains 27 candidate features. The extended integrity audit distinguishes direct target leakage, indirect construction-related dependencies, and information overlap between evaluation partitions.

\begin{table}[t]
\centering
\caption{Target-integrity and measurement-provenance audit requirements.}
\label{tab:supp_leakage_audit}
\small
\begin{tabular}{p{0.22\textwidth}p{0.35\textwidth}p{0.33\textwidth}}
\hline
\textbf{Potential Risk} & \textbf{Description} & \textbf{Required Control}\\
\hline
Direct target leakage &
Duplicate glucose fields or transformations that explicitly encode glucose concentration &
Exclude from candidate predictors\\

Label-derived leakage &
Binary diabetes labels or glycemic categories derived from the numerical target &
Retain exclusively as prediction targets or evaluation labels\\

Source-related leakage &
Source identifiers or source-specific attributes associated with target construction &
Exclude identifiers as predictors and conduct source-controlled evaluation\\

Synthetic feature dependency &
Statistically generated predictors conditioned on glucose concentration &
Audit generation procedures and separate synthetic evidence\\

Temporal leakage &
Predictors constructed using future observations or overlapping temporal windows &
Verify temporal alignment and causal feature-generation windows\\

Participant-related leakage &
Observations from the same participant distributed across different recorded groups &
Authenticate participant identifiers before participant-independent evaluation\\

Preprocessing leakage &
Imputation, scaling, feature ranking, or model tuning using held-out observations &
Fit all data-dependent transformations using development data only\\

Duplicate observations &
Identical or near-identical observations occurring across partitions &
Perform duplicate and cross-partition overlap checks\\
\hline
\end{tabular}
\end{table}

The controls summarized in Table~\ref{tab:supp_leakage_audit} distinguish the exclusions described in the preliminary experiment from additional integrity checks required before final validation. Removing explicit target-derived predictors does not independently establish that the resulting dataset is free from all forms of leakage.

In particular, synthetic optical attributes may contain indirect target information introduced during their generation. Similarly, physiological features derived from overlapping windows may retain substantial dependencies even when explicit recorded-group overlap has been eliminated.

\subsection{Recorded-Group Partitioning and Participant Authentication}

The preliminary PhysioCGM-derived evaluation contains 6,993 observations distributed across recorded-group-disjoint training, validation, and held-out test partitions.

\begin{table}[t]
\centering
\caption{Preliminary PhysioCGM-derived evaluation partitions.}
\label{tab:supp_data_partitions}
\small
\begin{tabular}{lrr}
\hline
\textbf{Partition} & \textbf{Records} & \textbf{Percentage}\\
\hline
Training & 4,752 & 67.95\%\\
Validation & 1,140 & 16.30\%\\
Held-out test & 1,101 & 15.74\%\\
\hline
Total & 6,993 & 100.00\%\\
\hline
\end{tabular}
\end{table}

Let $\mathcal{U}_{\mathrm{train}}$, $\mathcal{U}_{\mathrm{val}}$, and $\mathcal{U}_{\mathrm{test}}$ denote the recorded-group sets associated with the respective partitions. The preliminary partitioning protocol requires

\begin{equation}
\begin{aligned}
    \mathcal{U}_{\mathrm{train}}\cap
    \mathcal{U}_{\mathrm{val}}&=\varnothing,\\
    \mathcal{U}_{\mathrm{train}}\cap
    \mathcal{U}_{\mathrm{test}}&=\varnothing,\\
    \mathcal{U}_{\mathrm{val}}\cap
    \mathcal{U}_{\mathrm{test}}&=\varnothing.
\end{aligned}
\label{eq:supp_group_disjoint}
\end{equation}

Although this partitioning strategy reduces information overlap among observations sharing the same recorded-group identifier, it does not establish separation between authenticated participants.

The original PhysioCGM dataset contains ten participants, whereas the merged benchmark contains a larger number of recorded-group identifiers. The 37 recorded groups present in the preliminary held-out evaluation must therefore not be interpreted as 37 independent participants.

The extended validation requires establishing a mapping between each recorded group and its authenticated original participant identifier:

\begin{equation}
    h:\mathcal{U}\rightarrow\mathcal{P},
    \label{eq:supp_participant_mapping}
\end{equation}

where $\mathcal{U}$ denotes the recorded-group space and $\mathcal{P}$ denotes the original participant space. Once this mapping has been verified, participant-disjoint partitions can be established independently of the recorded-group representation.

Records with unresolved or inconsistent participant mappings must be documented and excluded from participant-independent analyses until their provenance has been resolved.

\subsection{Glycemic Distribution and Rare-State Representation}

The five-state formulation defined in Eq.~\eqref{eq:states} of the main manuscript is applied consistently across all analytical settings. Table~\ref{tab:supp_glycemic_distribution} compares the full merged benchmark with the primary held-out PhysioCGM-derived partition.

\begin{table*}[!h]
\centering
\caption{Glycemic state distributions in the full merged benchmark and preliminary held-out PhysioCGM-derived partition. Percentages describe record distributions rather than clinical time-in-range measurements.}
\label{tab:supp_glycemic_distribution}
\small
\begin{tabular}{llrrrr}
\hline
\textbf{Glycemic State} &
\textbf{Range (mg/dL)} &
\multicolumn{2}{c}{\textbf{Full Benchmark}} &
\multicolumn{2}{c}{\textbf{Held-out Partition}}\\
\cline{3-6}
& & \textbf{Count} & \textbf{Percentage} &
\textbf{Count} & \textbf{Percentage}\\
\hline
Level-2 hypoglycemia & $y<54$ & 214 & 1.36\% & 25 & 2.27\%\\
Level-1 hypoglycemia & $54\leq y<70$ & 364 & 2.32\% & 47 & 4.27\%\\
Target range & $70\leq y\leq180$ & 12,899 & 82.05\% & 823 & 74.75\%\\
Level-1 hyperglycemia & $180<y\leq250$ & 1,818 & 11.56\% & 188 & 17.08\%\\
Level-2 hyperglycemia & $y>250$ & 425 & 2.70\% & 18 & 1.63\%\\
\hline
Total & -- & 15,720 & 100.00\% & 1,101 & 100.00\%\\
\hline
\end{tabular}
\end{table*}

Both distributions exhibit substantial target imbalance. The limited number of observations at glycemic extremes motivates range-aware feature selection but also constrains the statistical precision of worst-range predictive estimates.

During extended participant-independent evaluation, state-specific observation counts and participant-level support should be reported alongside corresponding prediction errors. A glycemic state absent from a particular evaluation partition is treated as undefined rather than assigned zero prediction error.

\subsection{Required Data-Audit Deliverables}

Before completing the integrated QIFSXAI-CGM evaluation, the following data-integrity deliverables should be produced:

\begin{itemize}
    \item A complete source-level inventory documenting measurement protocols, reference glucose definitions, and recorded or synthetic provenance.
    \item A feature-level data dictionary describing units, native sensing modalities, transformations, and feature-generation procedures.
    \item A documented list of excluded target-derived and leakage-prone predictors.
    \item An authenticated mapping between recorded-group identifiers and original participant identifiers, where recoverable.
    \item Duplicate, temporal-overlap, and cross-partition integrity reports.
    \item Reproducible partition manifests containing training, validation, and test record identifiers.
    \item Glycemic-state support summaries for each source, participant, and evaluation partition.
    \item A documented record of unresolved provenance and measurement-authenticity limitations.
\end{itemize}

These deliverables provide the foundation for reproducible evaluation of compact physiological feature selection. Until the corresponding audits are completed, the current findings remain retrospective and conditional on the available merged benchmark.

\section{Extended Optimization Algorithms}
\label{supp:optimization_algorithms}

This section provides the detailed computational procedures supporting the reliability-aware feature-selection framework introduced in Section~\ref{sec:methodology} of the main manuscript. The procedures distinguish the preliminary RA-LS method from the proposed exact-budget quantum-inspired optimizer.

\subsection{Reliability-Aware Exact-Budget Local Search}

The RA-LS method investigates the contribution of range-dependent predictive risk independently of the structural components and quantum-inspired search mechanism of QIFSXAI. Following Eq.~\eqref{eq:reliability} of the main manuscript, the objective combines aggregate validation MAE and worst-range validation MAE under an exact feature-budget constraint.

Let $\mathcal{F}=\{1,\ldots,d\}$ denote the candidate feature indices. Mutual-information relevance between feature $X_j$ and glucose target $Y$ is defined as

\begin{equation}
    I(X_j;Y)=
    \int\!\!\int p(x_j,y)
    \log\frac{p(x_j,y)}{p(x_j)p(y)}
    \,dx_j\,dy,
\end{equation}

for continuous variables, with an appropriate empirical estimator applied exclusively to training observations.

Let $\mathcal{F}_{\mathrm{MI}}^{(m)}$ denote the shortlist containing the $m$ highest-ranked features, where $k\leq m\leq d$. The initial subset is constructed as

\begin{equation}
    S_0=
    \operatorname{TopK}_{j\in\mathcal{F}}
    I(X_j;Y).
\end{equation}

Although mutual-information ranking provides a computationally efficient initialization, individually informative features do not necessarily constitute the subset that minimizes range-dependent prediction error. The initial subset is therefore refined through one-for-one feature exchanges.

For a current feature subset $S$, the admissible neighborhood is defined as

\begin{equation}
\begin{aligned}
    \mathcal{N}(S)=\big\{
    &(S\setminus\{a\})\cup\{b\}:\\
    &a\in S,\;
    b\in\mathcal{F}_{\mathrm{MI}}^{(m)}\setminus S
    \big\}.
\end{aligned}
\label{eq:supp_swap_neighborhood}
\end{equation}

Every admissible exchange preserves the exact feature budget because $|S'|=|S|=k$ for all $S'\in\mathcal{N}(S)$. Assuming that the selected features belong to the mutual-information shortlist, the complete one-swap neighborhood contains

\begin{equation}
    |\mathcal{N}(S)|=k(m-k)
\end{equation}

candidate subsets. Restricting the search to this shortlist reduces computational expenditure but may exclude informative feature combinations outside the retained candidate space.

The objective difference associated with a candidate exchange is

\begin{equation}
    \Delta J(S',S)=J(S')-J(S).
\end{equation}

A negative value indicates an improvement in the reliability-aware validation objective. The standardized best-improvement strategy selects

\begin{equation}
    S_{\mathrm{next}}=
    \arg\min_{S'\in\mathcal{N}(S)\cup\{S\}}J(S'),
\end{equation}

subject to the available candidate-evaluation budget.

Algorithm~\ref{alg:supp_ra_ls} presents the standardized RA-LS implementation used to define controlled local-search comparisons.

\begin{algorithm}[t]
\caption{Reliability-Aware Exact-Budget Local Search}
\label{alg:supp_ra_ls}
\small
\begin{algorithmic}[1]
\Require Training data $\mathcal{D}_{\mathrm{train}}$, validation data $\mathcal{D}_{\mathrm{val}}$, candidate features $\mathcal{F}$, feature budget $k$, shortlist size $m$, reliability coefficient $\lambda$, evaluation budget $Q_{\max}\geq1$
\Ensure Selected subset $\hat{S}_{\mathrm{LS}}$
\State Estimate mutual-information relevance using training data
\State Construct ranked shortlist $\mathcal{F}_{\mathrm{MI}}^{(m)}$
\State Initialize $S$ with the top-$k$ ranked features
\State Evaluate $J(S)$ using Eq.~\eqref{eq:reliability}
\State Initialize cache $\mathcal{C}\gets\{S\mapsto J(S)\}$
\State $Q\gets1$
\While{$Q<Q_{\max}$}
    \State $S_{\mathrm{next}}\gets S$
    \State $J_{\mathrm{next}}\gets\mathcal{C}[S]$
    \ForAll{$S'\in\mathcal{N}(S)$ in deterministic order}
        \If{$S'\notin\mathcal{C}$}
            \If{$Q\geq Q_{\max}$}
                \State \textbf{break}
            \EndIf
            \State Fit regression model using subset $S'$
            \State Generate validation predictions
            \State Compute $L_{\mathrm{global}}(S')$ and $L_{\mathrm{worst}}(S')$
            \State $\mathcal{C}[S']\gets J(S')$
            \State $Q\gets Q+1$
        \EndIf
        \If{$\mathcal{C}[S']<J_{\mathrm{next}}$}
            \State $S_{\mathrm{next}}\gets S'$
            \State $J_{\mathrm{next}}\gets\mathcal{C}[S']$
        \EndIf
    \EndFor
    \If{$S_{\mathrm{next}}=S$}
        \State \textbf{break}
    \EndIf
    \State $S\gets S_{\mathrm{next}}$
\EndWhile
\State $\hat{S}_{\mathrm{LS}}\gets\arg\min_{S'\in\operatorname{keys}(\mathcal{C})}\mathcal{C}[S']$
\State \Return $\hat{S}_{\mathrm{LS}}$
\end{algorithmic}
\end{algorithm}

The preliminary RA-LS experiments use $k=10$ and $\lambda=0.30$. The standardized algorithm excludes feature redundancy, selector consensus, and acquisition-burden penalties, allowing controlled investigation of the range-dependent objective. Setting $\lambda=0$ yields the corresponding aggregate-error local-search baseline.

The retained subset represents the best evaluated candidate rather than a guaranteed global optimum. The historical RA-LS implementation must be reconciled with Algorithm~\ref{alg:supp_ra_ls}, particularly regarding shortlist size, neighborhood traversal, stopping conditions, and evaluation budget, before claiming exact experimental reproduction.

\subsection{Exact-Budget Conditional Feature-Mask Sampling}

The proposed QIFSXAI-CGM optimizer represents candidate feature-selection decisions using Bernoulli parameters derived from angular search states, as defined in Eq.~\eqref{eq:quantum_inspired_state} of the main manuscript.

Independent sampling from these Bernoulli variables generally produces masks with varying cardinalities. To enforce the exact-budget constraint, candidate masks are sampled from the conditional distribution defined in Eq.~\eqref{eq:conditional_sampling}.

Let $\mathbf{p}=(p_1,\ldots,p_d)$ denote the Bernoulli parameters for the current iteration. The probability of selecting exactly $b$ features from the first $j$ variables is

\begin{equation}
    F(j,b)=
    \Pr\left(\sum_{\ell=1}^{j}Z_{\ell}=b\right),
\end{equation}

where $Z_{\ell}\sim\operatorname{Bernoulli}(p_{\ell})$ are independent before conditioning.

The forward recurrence is given by Eq.~\eqref{eq:sampling_dp}, with boundary conditions

\begin{equation}
    F(0,b)=
    \begin{cases}
        1, & b=0,\\
        0, & b\neq0.
    \end{cases}
\end{equation}

For infeasible states, including $b<0$ or $b>j$, the corresponding probability is zero. The probability of satisfying the exact-budget constraint is

\begin{equation}
    Z_k=F(d,k).
\end{equation}

Backward conditional sampling begins at $j=d$ with a remaining feature budget $b=k$. At each position, the inclusion probability is obtained from Eq.~\eqref{eq:conditional_inclusion}. The resulting binary decision updates the remaining budget according to $b\leftarrow b-z_j$.

Two deterministic boundary cases simplify the sampling procedure: if $b=0$, all remaining features are excluded; if $b=j$, all remaining features are included.

Algorithm~\ref{alg:supp_exact_sampling} provides the detailed procedure for constructing the forward table and generating an exact-budget population.

\begin{algorithm}[t]
\caption{Exact-Budget Conditional Feature-Mask Sampling}
\label{alg:supp_exact_sampling}
\small
\begin{algorithmic}[1]
\Require Bernoulli parameters $\mathbf{p}\in(0,1)^d$, feature budget $1\leq k\leq d$, population size $P\geq1$
\Ensure Forward table $F$, population $\mathcal{P}$ of exact-$k$ feature masks
\State Initialize $F(j,b)\gets0$ for all valid indices
\State $F(0,0)\gets1$
\For{$j=1$ to $d$}
    \For{$b=0$ to $\min(j,k)$}
        \State $F(j,b)\gets(1-p_j)F(j-1,b)$
        \If{$b>0$}
            \State $F(j,b)\gets F(j,b)+p_jF(j-1,b-1)$
        \EndIf
    \EndFor
\EndFor
\State Verify $F(d,k)>0$
\State Initialize empty population $\mathcal{P}$
\For{$s=1$ to $P$}
    \State Initialize $\mathbf{z}\gets\mathbf{0}$
    \State $b\gets k$
    \For{$j=d$ down to $1$}
        \If{$b=0$}
            \State $z_j\gets0$
        \ElsIf{$b=j$}
            \State $z_j\gets1$
        \Else
            \State $\tau_j\gets\dfrac{p_jF(j-1,b-1)}{F(j,b)}$
            \State Sample $u\sim\mathcal{U}(0,1)$
            \State $z_j\gets\mathbb{I}(u<\tau_j)$
        \EndIf
        \State $b\gets b-z_j$
    \EndFor
    \State Verify $\sum_{j=1}^{d}z_j=k$
    \State Append $\mathbf{z}$ to $\mathcal{P}$
\EndFor
\State \Return $F,\mathcal{P}$
\end{algorithmic}
\end{algorithm}

The forward table is constructed once for each probability configuration and reused across all population samples. This reduces repeated computation and ensures that every generated mask satisfies the exact feature-budget constraint without post-sampling repair.

\subsection{Backward Dynamic Programming and Conditioned Marginals}

The Bernoulli parameter $p_j^{(t)}$ does not generally represent the actual inclusion probability of feature $j$ after conditioning on the exact feature budget. The conditioned marginal is formally defined as

\begin{equation}
    \mu_j^{(t)}=
    \sum_{\mathbf{z}\in\Omega_k}
    z_jP_t(\mathbf{z}\mid\Omega_k).
\end{equation}

Direct evaluation requires enumeration of all feasible subsets. The proposed optimizer avoids this enumeration by combining forward and backward dynamic-programming probabilities.

Let $G_t(j,b)$ denote the probability of selecting exactly $b$ features from positions $j$ through $d$. Its backward recurrence is

\begin{equation}
\begin{aligned}
    G_t(j,b)={}&(1-p_j^{(t)})G_t(j+1,b)\\
    &+p_j^{(t)}G_t(j+1,b-1),
\end{aligned}
\label{eq:supp_backward_recurrence}
\end{equation}

with boundary conditions

\begin{equation}
    G_t(d+1,b)=\mathbb{I}(b=0).
\end{equation}

As with the forward table, infeasible cardinality values are assigned zero probability. In particular, $G_t(j,b)=0$ when $b<0$ or $b>d-j+1$.

The conditioned marginal probabilities are then computed using Eq.~\eqref{eq:conditioned_marginal} of the main manuscript.

Algorithm~\ref{alg:supp_conditioned_marginals} summarizes the corresponding computational procedure.

\begin{algorithm}[t]
\caption{Conditioned Marginal Probability Computation}
\label{alg:supp_conditioned_marginals}
\small
\begin{algorithmic}[1]
\Require Bernoulli parameters $\mathbf{p}\in(0,1)^d$, feature budget $k$, forward table $F$
\Ensure Backward table $G$, conditioned marginals $\boldsymbol{\mu}$
\State Initialize $G(j,b)\gets0$ for all valid indices
\State $G(d+1,0)\gets1$
\For{$j=d$ down to $1$}
    \For{$b=0$ to $\min(k,d-j+1)$}
        \State $G(j,b)\gets(1-p_j)G(j+1,b)$
        \If{$b>0$}
            \State $G(j,b)\gets G(j,b)+p_jG(j+1,b-1)$
        \EndIf
    \EndFor
\EndFor
\State $Z_k\gets F(d,k)$
\State Verify $Z_k>0$
\For{$j=1$ to $d$}
    \State $h_j\gets0$
    \For{$b=0$ to $k-1$}
        \State $h_j\gets h_j+F(j-1,b)G(j+1,k-1-b)$
    \EndFor
    \State $\mu_j\gets p_jh_j/Z_k$
\EndFor
\State Verify $0\leq\mu_j\leq1$ for all $j$
\State Verify $\sum_{j=1}^{d}\mu_j=k$ within numerical tolerance
\State \Return $G,\boldsymbol{\mu}$
\end{algorithmic}
\end{algorithm}

Because every candidate drawn from the conditional distribution contains exactly $k$ selected features, the conditioned marginal probabilities satisfy

\begin{equation}
    \sum_{j=1}^{d}\mu_j^{(t)}=k.
    \label{eq:supp_marginal_sum}
\end{equation}

This identity provides a direct numerical consistency check for the implementation.

The corresponding elite inclusion frequencies defined in Eq.~\eqref{eq:elite_inclusion} also satisfy

\begin{equation}
    \sum_{j=1}^{d}\overline{z}_j^{(t)}=k.
\end{equation}

Consequently, before angular clipping, the sum of the elite-frequency and conditioned-marginal differences is zero:

\begin{equation}
    \sum_{j=1}^{d}
    \left(\overline{z}_j^{(t)}-\mu_j^{(t)}\right)=0.
\end{equation}

This property concerns the update direction and does not imply that the sum of the Bernoulli parameters remains constant after the nonlinear angular transformation and clipping operations.

\subsection{Search-State Initialization and Update Schedule}

The search-state initialization combines normalized mutual-information relevance and selector consensus according to Eq.~\eqref{eq:initialization}. The exploration bound $\epsilon_p$ ensures that each underlying Bernoulli parameter remains strictly between zero and one.

The initial reference configuration uses $\omega=0.50$ and $\epsilon_p=0.01$. Consequently, the corresponding probability and angular bounds are

\begin{equation}
\begin{aligned}
    p_{\min}&=\epsilon_p,\\
    p_{\max}&=1-\epsilon_p,\\
    \theta_{\min}&=\arcsin\sqrt{\epsilon_p},\\
    \theta_{\max}&=\arcsin\sqrt{1-\epsilon_p}.
\end{aligned}
\end{equation}

For $T>1$, the update rate follows a linearly decreasing schedule:

\begin{equation}
    \nu_t=
    \nu_{\max}-
    (\nu_{\max}-\nu_{\min})
    \frac{t}{T-1},
    \qquad t=0,\ldots,T-1,
    \label{eq:supp_update_schedule}
\end{equation}

with $\nu_0=\nu_{\max}$ when $T=1$. The initial development configuration uses $\nu_{\max}=0.10$ and $\nu_{\min}=0.01$.

Larger update rates during early iterations allow the search distribution to respond more rapidly to elite candidates, while smaller rates during later iterations moderate subsequent changes. These settings constitute a proposed heuristic schedule rather than an experimentally established optimal policy.

The angular update defined in Eq.~\eqref{eq:quantum_state_update} uses conditioned marginal probabilities instead of unconditioned Bernoulli parameters. This distinction is necessary because conditioning on the feature budget introduces statistical dependencies among feature-selection decisions.

The proposed update is an elite-guided heuristic and is not presented as an exact gradient-descent procedure or a proof of convergence to the global optimum.

\subsection{Candidate Evaluation and Caching}

Each candidate subset is evaluated using the downstream regression model and the integrated objective defined in Eq.~\eqref{eq:integrated_reliability}. The evaluation procedure consists of restricting the training and validation feature matrices to the candidate subset, fitting the regression model, generating validation predictions, and calculating the global and worst-range predictive risks together with the structural objective components.

For a fixed evaluation configuration $\kappa$, the candidate score can be represented as

\begin{equation}
    \mathcal{C}_{\kappa}[\mathbf{z}]
    =\mathcal{E}_{\mathrm{CGM}}(S(\mathbf{z})),
\end{equation}

where $\kappa$ identifies the training and validation partitions, preprocessing configuration, model hyperparameters, candidate-evaluation seed, objective coefficients, and structural feature definitions.

Cached objective values may be reused only when the complete evaluation configuration remains unchanged. Changing the validation partition, downstream model, preprocessing configuration, or objective coefficients invalidates the corresponding cached energy values.

Let $Q_{\mathrm{sample}}$ denote the number of candidate instances processed by the search and $Q_{\mathrm{unique}}$ denote the number of distinct subsets evaluated. The cache-hit proportion is defined as

\begin{equation}
    H_{\mathrm{cache}}=
    1-\frac{Q_{\mathrm{unique}}}{Q_{\mathrm{sample}}},
    \qquad Q_{\mathrm{sample}}>0.
\end{equation}

Both quantities should be recorded because population sampling may repeatedly generate previously evaluated subsets. The unique candidate-evaluation budget applies to $Q_{\mathrm{unique}}$, whereas the iteration limit constrains the number of population-generation operations.

Repeated candidate instances may contribute to the elite population even when their objective values are retrieved from the cache. This preserves the population-based search formulation while avoiding unnecessary regression model refitting.

\subsection{Termination and Computational Safeguards}

The proposed integrated search terminates when either the maximum iteration count $T$ or the unique candidate-evaluation budget $Q_{\max}$ is reached. The best evaluated subset is retained according to Eq.~\eqref{eq:best_quantum_subset}.

The implementation must enforce the following conditions:

\begin{itemize}
    \item Every sampled and evaluated candidate satisfies the exact feature-budget constraint.
    \item Training-derived preprocessing and feature relevance estimates remain independent of the held-out evaluation partition.
    \item The reference normalization loss $L_{\mathrm{ref}}$ is finite and strictly positive.
    \item Candidate objective values remain finite and are computed using consistent validation observations.
    \item Missing glycemic states are excluded from range-specific maxima rather than assigned zero error.
    \item Forward and backward probability tables produce consistent normalization constants.
    \item Conditioned marginal probabilities satisfy Eq.~\eqref{eq:supp_marginal_sum} within numerical tolerance.
    \item Candidate caching remains restricted to identical evaluation configurations.
    \item Equal-energy candidates are ranked using a deterministic rule, such as lexicographic ordering of feature indices.
    \item Unique candidate evaluations never exceed the prescribed computational budget.
\end{itemize}

For larger feature spaces or extreme probability configurations, scaled dynamic programming or log-domain probability calculations may be necessary to prevent numerical underflow. Any numerical stabilization procedure must preserve the intended conditional sampling distribution.

The implementation should additionally record the random seeds, evaluated feature masks, objective components, search-state trajectories, best encountered energy, and termination reason for each optimization run.

\subsection{Implementation Verification}

Before conducting the integrated optimization experiments, the individual computational components should be verified using controlled small-dimensional test cases. Table~\ref{tab:supp_optimizer_verification} summarizes the proposed verification requirements.

\begin{table*}[t]
\centering
\caption{Required verification tests for the proposed optimization components. These tests define implementation requirements rather than completed validation results.}
\label{tab:supp_optimizer_verification}
\small
\begin{tabular}{p{0.20\textwidth}p{0.31\textwidth}p{0.39\textwidth}}
\hline
\textbf{Component} & \textbf{Verification Test} & \textbf{Expected Property}\\
\hline

Exact-budget sampling &
Generate masks across multiple values of $d$ and $k$ &
Every candidate contains exactly $k$ selected features\\

Conditional distribution &
Compare dynamic-programming probabilities with exhaustive enumeration for small feature spaces &
Equivalent normalized probabilities within numerical tolerance\\

Conditioned marginals &
Compare forward--backward estimates with enumerated marginal probabilities &
Agreement with exact marginals and $\sum_j\mu_j=k$\\

Uniform initialization &
Assign identical Bernoulli parameters to all features &
All feasible exact-$k$ subsets have equal conditional probability\\

Boundary cases &
Evaluate $k=1$ and $k=d$ &
Valid one-feature or full-feature subsets without numerical failure\\

Angular updating &
Apply controlled elite-frequency and marginal differences &
Correct update direction and preservation of angular bounds\\

Objective recovery &
Remove reliability or structural terms from the integrated objective &
Recovery of the corresponding matched baseline objectives up to positive scaling where applicable\\

Candidate caching &
Reevaluate an identical subset under an unchanged configuration &
Identical objective value without redundant model fitting\\

Budget enforcement &
Run optimization with a small unique evaluation limit &
No evaluation beyond $Q_{\max}$\\

Best-candidate retention &
Compare the returned subset against all cached objective values &
Returned subset has the lowest evaluated energy\\

Reproducibility &
Repeat optimization under identical data, configuration, and seeds &
Consistent sampled candidates, objective values, and selected subset under deterministic execution\\
\hline
\end{tabular}
\end{table*}

Successful completion of these tests would establish computational consistency of the implemented optimization components. It would not independently establish predictive superiority, participant-independent generalization, or quantum computational advantage. These claims require the controlled empirical evaluations specified in the main manuscript.

\section{Mathematical Derivations, Computational Complexity, and QUBO Formulation}
\label{supp:mathematical_derivations}

This section provides the mathematical justification for the exact-budget sampling mechanism, conditioned marginal probabilities, objective-recovery relationships, and computational complexity of the proposed QIFSXAI-CGM framework. The relationship between the integrated wrapper objective and reduced-scale quadratic optimization is also examined.

\subsection{Derivation of the Exact-Budget Sampling Distribution}

For a fixed iteration $t$, let $Z_j$ denote an independent Bernoulli random variable with parameter $p_j^{(t)}$. For notational simplicity, the iteration index is omitted throughout this derivation. The unconditioned probability of generating a binary feature mask $\mathbf{z}$ is

\begin{equation}
    P(\mathbf{z})=
    \prod_{j=1}^{d}p_j^{z_j}(1-p_j)^{1-z_j}.
\end{equation}

Let $K=\sum_{j=1}^{d}Z_j$ denote the number of selected features. Conditioning the sampling distribution on $K=k$ yields

\begin{equation}
\begin{aligned}
    P(\mathbf{z}\mid K=k)
    &=\frac{P(\mathbf{z},K=k)}{P(K=k)}\\
    &=\frac{\prod_{j=1}^{d}
    p_j^{z_j}(1-p_j)^{1-z_j}}
    {\sum_{\mathbf{u}\in\Omega_k}
    \prod_{j=1}^{d}p_j^{u_j}(1-p_j)^{1-u_j}},
\end{aligned}
\label{eq:supp_conditioning_proof}
\end{equation}

for $\mathbf{z}\in\Omega_k$, and zero otherwise. This establishes the conditional distribution introduced in Eq.~\eqref{eq:conditional_sampling} of the main manuscript.

The normalization constant corresponds to the probability of selecting exactly $k$ features under the unconditioned Bernoulli distribution:

\begin{equation}
    Z_k=P(K=k)=F(d,k).
\end{equation}

The forward recurrence in Eq.~\eqref{eq:sampling_dp} follows from the law of total probability by conditioning on the inclusion or exclusion of the $j$th feature:

\begin{equation}
\begin{aligned}
    F(j,b)
    &=P(Z_j=0)F(j-1,b)\\
    &\quad+P(Z_j=1)F(j-1,b-1)\\
    &=(1-p_j)F(j-1,b)\\
    &\quad+p_jF(j-1,b-1).
\end{aligned}
\end{equation}

Similarly, Bayes' rule gives the probability of including feature $j$, conditional on selecting exactly $b$ features from the first $j$ positions:

\begin{equation}
\begin{aligned}
    P\left(Z_j=1\mid\sum_{\ell=1}^{j}Z_\ell=b\right)
    &=\frac{P\left(Z_j=1,\sum_{\ell=1}^{j}Z_\ell=b\right)}
    {F(j,b)}\\
    &=\frac{p_jF(j-1,b-1)}{F(j,b)}.
\end{aligned}
\end{equation}

Sequential backward sampling therefore generates masks according to the intended conditional distribution while preserving the exact cardinality constraint.

\subsection{Equivalent Weighted-Subset Representation}

The conditioned Bernoulli distribution admits an equivalent representation in terms of feature-selection odds. Define

\begin{equation}
    w_j^{\mathrm{odds}}=\frac{p_j}{1-p_j},
    \qquad 0<p_j<1.
\end{equation}

For a feasible subset $S$ containing exactly $k$ features,

\begin{equation}
    P(S\mid |S|=k)=
    \frac{\prod_{j\in S}w_j^{\mathrm{odds}}}
    {\sum_{A:|A|=k}\prod_{\ell\in A}w_\ell^{\mathrm{odds}}}.
    \label{eq:supp_weighted_subset}
\end{equation}

This representation follows by factoring $\prod_{j=1}^{d}(1-p_j)$ from the numerator and denominator of Eq.~\eqref{eq:supp_conditioning_proof}.

Under the angular parameterization $p_j=\sin^2(\theta_j)$, the corresponding odds are

\begin{equation}
    w_j^{\mathrm{odds}}=\tan^2(\theta_j).
\end{equation}

When all Bernoulli parameters are identical, every feasible subset receives the same probability:

\begin{equation}
    P(S\mid |S|=k)=\binom{d}{k}^{-1}.
\end{equation}

The equivalent odds representation clarifies that the proposed quantum-inspired sampling mechanism remains a classical probability-based combinatorial search. Its methodological effectiveness must therefore be distinguished from the mathematical representation used to parameterize the search distribution.

\subsection{Derivation of Conditioned Marginal Probabilities}

The conditioned marginal inclusion probability of feature $j$ is defined as

\begin{equation}
    \mu_j=P(Z_j=1\mid K=k).
\end{equation}

When feature $j$ is selected, exactly $k-1$ additional features must be selected from the remaining $d-1$ positions. These remaining selections can be decomposed into $b$ features preceding position $j$ and $k-1-b$ features following it.

Using the independence of the Bernoulli variables before conditioning,

\begin{equation}
\begin{aligned}
    P(Z_j=1,K=k)
    =p_j\sum_{b=0}^{k-1}
    F(j-1,b)G(j+1,k-1-b),
\end{aligned}
\end{equation}

where $F$ and $G$ denote the forward and backward dynamic-programming tables, respectively. Dividing by $P(K=k)=F(d,k)$ yields

\begin{equation}
    \mu_j=
    \frac{p_j
    \sum_{b=0}^{k-1}F(j-1,b)G(j+1,k-1-b)}
    {F(d,k)}.
\end{equation}

This establishes the conditioned marginal expression in Eq.~\eqref{eq:conditioned_marginal} without requiring exhaustive enumeration of the feasible feature subsets.

Furthermore, linearity of expectation gives

\begin{equation}
\begin{aligned}
    \sum_{j=1}^{d}\mu_j
    &=\sum_{j=1}^{d}\mathbb{E}[Z_j\mid K=k]\\
    &=\mathbb{E}\left[\sum_{j=1}^{d}Z_j\mid K=k\right]\\
    &=k.
\end{aligned}
\end{equation}

This identity provides the mathematical justification for the numerical consistency condition in Eq.~\eqref{eq:supp_marginal_sum}.

\subsection{Interpretation of the Elite-Guided Angular Update}

The relationship between conditioned marginal probabilities and the proposed update mechanism can be examined through an alternative log-odds parameterization. Let

\begin{equation}
    a_j=\log\frac{p_j}{1-p_j}.
\end{equation}

The exact-budget sampling distribution can then be written as

\begin{equation}
\begin{aligned}
    P_{\mathbf{a}}(\mathbf{z}\mid\Omega_k)
    &=\exp\left(
    \sum_{j=1}^{d}a_jz_j-A(\mathbf{a})
    \right),\\
    A(\mathbf{a})
    &=\log\sum_{\mathbf{u}\in\Omega_k}
    \exp\left(\sum_{j=1}^{d}a_ju_j\right).
\end{aligned}
\label{eq:supp_exponential_family}
\end{equation}

For a fixed elite population, the average conditional log-likelihood is

\begin{equation}
    \mathcal{L}_{\mathrm{elite}}(\mathbf{a})
    =\sum_{j=1}^{d}a_j\overline{z}_j-A(\mathbf{a}),
\end{equation}

where $\overline{z}_j$ denotes the empirical elite inclusion frequency.

Differentiating the log-partition function gives

\begin{equation}
    \frac{\partial A(\mathbf{a})}{\partial a_j}
    =\mathbb{E}_{\mathbf{a}}[Z_j\mid\Omega_k]
    =\mu_j.
\end{equation}

Consequently,

\begin{equation}
    \frac{\partial\mathcal{L}_{\mathrm{elite}}}
    {\partial a_j}
    =\overline{z}_j-\mu_j.
    \label{eq:supp_logodds_gradient}
\end{equation}

This relationship provides a mathematical interpretation of the elite-frequency and conditioned-marginal difference used in Eq.~\eqref{eq:quantum_state_update}.

However, the proposed optimizer applies this difference directly in the angular parameter space rather than the log-odds space. Since $a_j=\log(\tan^2\theta_j)$, the corresponding angular gradient is

\begin{equation}
    \frac{\partial\mathcal{L}_{\mathrm{elite}}}
    {\partial\theta_j}
    =\frac{4(\overline{z}_j-\mu_j)}
    {\sin(2\theta_j)}.
\end{equation}

The proposed angular update therefore retains the direction of the elite log-likelihood gradient for interior angular states while using a different coordinate-dependent update magnitude and bounded clipping. It may be interpreted as a diagonally rescaled gradient-inspired heuristic for a fixed elite population, rather than exact angular gradient ascent or direct differentiation of the downstream predictive objective.

This connection further motivates comparison with classical estimation-of-distribution methods and matched log-odds-based optimization. It does not establish convergence of the full adaptive search to a global optimum.

\subsection{Recovery of Baseline Objectives}

The integrated objective defined in Eq.~\eqref{eq:integrated_reliability} generalizes the original QIFSXAI-REG and preliminary RA-LS objectives under consistent normalization and structural definitions.

When $\beta=0$,

\begin{equation}
\begin{aligned}
    \mathcal{E}_{\mathrm{CGM}}(S)
    \big|_{\beta=0}
    ={}&\alpha\frac{L_{\mathrm{global}}(S)}{L_{\mathrm{ref}}}
    +\gamma R(S)\\
    &+\delta[1-C(S)]+\eta B(S).
\end{aligned}
\end{equation}

This expression recovers the QIFSXAI-REG objective in Eq.~\eqref{eq:qifsxai} when $L_{\mathrm{global}}=\mathrm{MAE}_{\mathrm{inner}}$, $L_{\mathrm{ref}}=\mathrm{MAE}_{\mathrm{dummy}}$, and the structural definitions remain unchanged.

Alternatively, setting $\gamma=\delta=\eta=0$ with $\alpha>0$ gives

\begin{equation}
\begin{aligned}
    \mathcal{E}_{\mathrm{CGM}}(S)
    &=\frac{\alpha}{L_{\mathrm{ref}}}
    \left[
    L_{\mathrm{global}}(S)
    +\frac{\beta}{\alpha}L_{\mathrm{worst}}(S)
    \right]\\
    &=\frac{\alpha}{L_{\mathrm{ref}}}J(S),
\end{aligned}
\end{equation}

where $\lambda=\beta/\alpha$. Since $\alpha/L_{\mathrm{ref}}>0$, both objectives induce identical rankings over a common set of feasible subsets:

\begin{equation}
    \arg\min_{|S|=k}\mathcal{E}_{\mathrm{CGM}}(S)
    =\arg\min_{|S|=k}J(S).
\end{equation}

This objective equivalence does not imply that different optimization algorithms will encounter identical candidate subsets or return identical solutions under finite computational budgets. Accordingly, matched-objective comparisons and controlled ablation experiments are required to distinguish objective quality from search effectiveness.

\subsection{Computational Time and Memory Complexity}

The computational requirements of QIFSXAI-CGM arise from dynamic-programming calculations, population sampling, structural objective evaluation, and repeated downstream regression fitting.

For a fixed iteration, constructing the forward and backward probability tables requires $\mathcal{O}(dk)$ time and memory. Computing all conditioned marginal probabilities also requires $\mathcal{O}(dk)$ time, while generating a population of $P$ exact-budget masks requires $\mathcal{O}(Pd)$ operations.

Given a precomputed feature-correlation matrix and feature-level consensus scores, redundancy evaluation requires $\mathcal{O}(k^2)$ operations, consensus evaluation requires $\mathcal{O}(k)$ operations, and modality-aware acquisition burden requires $\mathcal{O}(k|\mathcal{M}|)$ operations under a dense feature-to-modality mapping.

Let $C_{\mathrm{fit}}(N_{\mathrm{train}},k)$ and $C_{\mathrm{pred}}(N_{\mathrm{val}},k)$ denote the downstream regression fitting and validation prediction costs, respectively. The expanded time-complexity expression corresponding to Eq.~\eqref{eq:computational_complexity} is

\begin{equation}
\begin{aligned}
    \mathcal{O}\big(
    &Tdk+TPd+TP\log P\\
    &+Q[C_{\mathrm{fit}}(N_{\mathrm{train}},k)\\
    &\quad+C_{\mathrm{pred}}(N_{\mathrm{val}},k)\\
    &\quad+N_{\mathrm{val}}+k^2+k|\mathcal{M}|]
    \big),
\end{aligned}
\end{equation}

where

\begin{equation}
    Q\leq\min\left\{TP,Q_{\max},\binom{d}{k}\right\}.
\end{equation}

This expression excludes one-time preprocessing and feature-ranking costs and assumes efficient cache access after candidate-mask encoding.

The auxiliary memory requirement, assuming explicit binary masks for cached candidate keys, can be bounded by

\begin{equation}
    \mathcal{O}\left(
    dk+Pd+d^2+dM+d|\mathcal{M}|+Qd
    \right),
    \label{eq:supp_memory_complexity}
\end{equation}

where $M$ denotes the number of feature selectors. The expression includes probability tables, sampled populations, pairwise feature correlations, selector scores, modality mappings, and cached candidate representations, while excluding the storage requirements of the underlying dataset and downstream predictive models.

\begin{table}[t]
\centering
\caption{Computational requirements of the proposed exact-budget optimization framework.}
\label{tab:supp_complexity}
\small
\begin{tabular}{l c l}
\hline
\textbf{Operation} & \textbf{Complexity} & \textbf{Execution Freqency}\\
\hline
Forward and backward DP & $\mathcal{O}(dk)$ & Per iteration\\
Conditioned marginals & $\mathcal{O}(dk)$ & Per iteration\\
Population sampling & $\mathcal{O}(Pd)$ & Per iteration\\
Elite ranking & $\mathcal{O}(P\log P)$ & Per iteration\\
Angular updating & $\mathcal{O}(d)$ & Per iteration\\
Redundancy evaluation & $\mathcal{O}(k^2)$ & Per unique subset\\
Consensus evaluation & $\mathcal{O}(k)$ & Per unique subset\\
Acquisition burden & $\mathcal{O}(k|\mathcal{M}|)$ & Per unique subset\\
Predictive risk calculation & $\mathcal{O}(N_{\mathrm{val}})$ & Per unique subset\\
Regression fitting and prediction & $\mathcal{O}(C_{\mathrm{model}})$ & Per unique subset\\
\hline
\end{tabular}
\end{table}

For the primary configuration with $d=27$ and $k=10$, the complete feasible search space contains 8,436,285 feature subsets. The proposed unique candidate-evaluation budget of 1,000 corresponds to approximately 0.0119\% of this space. This reduction in evaluated candidates illustrates the restricted computational search budget but does not establish optimality or efficiency relative to competing heuristics.

\subsection{Reduced-Scale QUBO Formulation}

Binary feature-selection variables naturally support quadratic combinatorial optimization when the objective consists of linear feature contributions and pairwise interactions \cite{mucke2023feature}. A general structural surrogate can be expressed as

\begin{equation}
    H_{\mathrm{struct}}(\mathbf{z})
    =\sum_{j=1}^{d}h_jz_j
    +\sum_{j<\ell}Q_{j\ell}z_jz_\ell,
    \label{eq:supp_qubo_structural}
\end{equation}

where $h_j$ denotes a linear feature contribution and $Q_{j\ell}$ denotes a pairwise interaction coefficient.

The exact feature-budget constraint can be incorporated through a quadratic penalty:

\begin{equation}
    H(\mathbf{z})
    =H_{\mathrm{struct}}(\mathbf{z})
    +\kappa\left(\sum_{j=1}^{d}z_j-k\right)^2,
    \label{eq:supp_qubo_penalty}
\end{equation}

where $\kappa>0$ controls the penalty associated with violations of the required cardinality.

Using the binary identity $z_j^2=z_j$, the penalty expands as

\begin{equation}
\begin{aligned}
    \left(\sum_{j=1}^{d}z_j-k\right)^2
    ={}&(1-2k)\sum_{j=1}^{d}z_j\\
    &+2\sum_{j<\ell}z_jz_\ell+k^2.
\end{aligned}
\end{equation}

Substituting this expansion into Eq.~\eqref{eq:supp_qubo_penalty} yields

\begin{equation}
\begin{aligned}
    H(\mathbf{z})
    ={}&\sum_{j=1}^{d}
    [h_j+\kappa(1-2k)]z_j\\
    &+\sum_{j<\ell}
    (Q_{j\ell}+2\kappa)z_jz_\ell\\
    &+\kappa k^2.
\end{aligned}
\label{eq:supp_qubo_expansion}
\end{equation}

The additive constant $\kappa k^2$ does not affect the minimizing feature subset. Thus, the penalized problem retains a quadratic binary structure.

A conservative sufficient penalty bound can be obtained from the maximum possible variation of the structural objective. Define

\begin{equation}
    B_H=\sum_{j=1}^{d}|h_j|
    +\sum_{j<\ell}|Q_{j\ell}|.
\end{equation}

For any two binary masks $\mathbf{z}$ and $\mathbf{u}$,

\begin{equation}
    |H_{\mathrm{struct}}(\mathbf{z})
    -H_{\mathrm{struct}}(\mathbf{u})|
    \leq B_H.
\end{equation}

Since an infeasible binary mask incurs a cardinality penalty of at least $\kappa$, choosing $\kappa>B_H$ is sufficient to ensure that every global minimizer of the penalized objective is feasible, provided that at least one exact-$k$ subset exists.

This bound is conservative and is provided as a theoretical sufficient condition rather than the experimentally verified penalty setting used in the historical reduced-scale solver audit. Explicitly constrained optimization offers an alternative that avoids the need to enforce cardinality through penalty calibration.

The complete QIFSXAI-CGM wrapper objective is not generally representable by Eq.~\eqref{eq:supp_qubo_structural}. Repeated downstream model fitting, range-specific prediction errors, and modality-activation dependencies introduce higher-order or implicit relationships that may require additional variables or surrogate approximations. Consequently, solving the reduced structural QUBO does not establish optimality for the integrated reliability-aware objective.

\subsection{Reduced-Scale Solver Evaluation}

The preliminary QUBO audit examines a restricted problem containing $d_{\mathrm{QUBO}}=8$ candidate features and an exact feature budget of $k_{\mathrm{QUBO}}=4$. The corresponding feasible space contains

\begin{equation}
    |\Omega_4|=\binom{8}{4}=70
\end{equation}

subsets, allowing exhaustive classical enumeration of the feasible reference solutions.

Let $H^{*}$ denote the exact feasible minimum and $H_{\mathrm{solver}}$ denote the objective value returned by an alternative solver. Solver quality and cardinality feasibility are characterized using

\begin{equation}
\begin{aligned}
    \Delta H&=H_{\mathrm{solver}}-H^{*},\\
    \Delta H_{\mathrm{rel}}
    &=\frac{H_{\mathrm{solver}}-H^{*}}
    {|H^{*}|+\epsilon},\\
    \Delta k&=
    \left|\sum_{j=1}^{d_{\mathrm{QUBO}}}z_j
    -k_{\mathrm{QUBO}}\right|,
\end{aligned}
\end{equation}

where $\epsilon>0$ provides numerical stability. Energy-gap comparisons are restricted to feasible outputs satisfying $\Delta k=0$.

\begin{table}[t]
\centering
\caption{Preliminary reduced-scale QUBO solver audit. The downstream regression task differs from the primary PhysioCGM-derived benchmark.}
\label{tab:supp_qubo_audit}
\small
\begin{tabular}{lcc}
\hline
\textbf{Solver} & $\boldsymbol{\Delta H}$ & \textbf{MAE (mg/dL)}\\
\hline
Exact enumeration & 0.0000 & 9.02\\
Simulated annealing & 0.0000 & --\\
QAOA-style ($p=2$) & 0.0314 & 8.80\\
\hline
\end{tabular}
\end{table}

As reported in Table~\ref{tab:supp_qubo_audit}, simulated annealing recovers the exact classical reference optimum, while the depth-two QAOA-style simulation \cite{farhi2014quantum} produces a nonzero energy gap of 0.0314. For the associated auxiliary regression task, the QAOA-style-selected subset achieves an MAE of 8.80~mg/dL, compared with 9.02~mg/dL for the exact-QUBO-selected subset.

The discrepancy between structural energy and downstream regression performance illustrates that optimizing a structural surrogate does not necessarily minimize predictive error. A higher-energy subset may yield a lower regression error when the surrogate does not fully capture downstream predictive relationships.

These preliminary results characterize solver behavior within a restricted auxiliary optimization setting. They do not establish quantum computational advantage, quantum hardware acceleration, or superior optimization of the complete QIFSXAI-CGM wrapper objective. Exact reproduction of the historical audit additionally requires the original structural coefficients, selected feature indices, penalty configuration, solver settings, and random seeds.

\section{Extended Experimental Protocols and Statistical Analysis}
\label{supp:experimental_protocols}

The extended experimental design complements Section~\ref{sec:experiments} of the main manuscript by specifying participant-independent evaluation, matched optimization comparisons, parameter sensitivity, and statistical assessment. Unless explicitly identified as completed, these procedures represent the proposed validation protocol.

\subsection{Nested Participant-Independent Evaluation}

Following authentication of the original participant identifiers, nested leave-one-subject-out (LOSO) evaluation will be conducted. Let $\mathcal{P}=\{1,\ldots,N_p\}$ denote the authenticated participant set, and let $v_i=h(u_i)$ denote the authenticated participant identifier obtained from the recorded-group mapping defined in Eq.~\eqref{eq:supp_participant_mapping}. For each outer fold $p\in\mathcal{P}$, the development and evaluation partitions are defined as

\begin{equation}
\begin{aligned}
    \mathcal{D}_{\mathrm{dev}}^{(p)}
    &=\{(\mathbf{x}_i,y_i):v_i\neq p\},\\
    \mathcal{D}_{\mathrm{test}}^{(p)}
    &=\{(\mathbf{x}_i,y_i):v_i=p\},
\end{aligned}
\end{equation}

where $u_i$ denotes the recorded-group identifier and $v_i$ denotes the corresponding authenticated participant identifier. Only observations with verified participant mappings are included in this evaluation.

Within each outer development partition, participant-disjoint inner folds are used for preprocessing, feature selection, model configuration, and hyperparameter tuning. All data-dependent transformations and structural feature-selection statistics are estimated exclusively from the corresponding inner training partitions. Candidate predictive risks are calculated from pooled inner out-of-fold predictions. Glycemic states absent from the corresponding reference observations are treated as undefined and excluded from worst-range error calculations.

After selecting the feature subset and model configuration, preprocessing transformations and downstream regression and classification models are refitted using the complete outer development partition and evaluated on the excluded participant. No outer-fold evaluation results are used to revise feature selection, objective coefficients, optimization parameters, or model configurations.

\subsection{Matched Baseline and Optimizer Comparisons}

The controlled ablation configurations in Table~\ref{tab:ablation_configurations} of the main manuscript investigate the individual contributions of predictive reliability, structural feature-selection criteria, and the quantum-inspired search mechanism.

To isolate search effectiveness, competing optimizers must minimize the same objective over an identical feasible feature space. In particular, comparisons between shortlist-restricted local search and unrestricted probabilistic search must either use a common candidate domain or explicitly report differences in search-space accessibility.

\begin{table}[!h]
\centering
\caption{Extended comparative evaluation design.}
\label{tab:supp_comparison_design}
\small
\begin{tabular}{p{0.20\textwidth}p{0.33\textwidth}p{0.37\textwidth}}
\hline
\textbf{Comparison} & \textbf{Methods} & \textbf{Evaluation Purpose}\\
\hline
Conventional selection &
MI, correlation, mRMR, RFE, sequential selection &
Assess predictive utility relative to established feature-selection methods\\

Objective ablation &
Configurations A1--A10 &
Isolate reliability and structural objective components\\

Matched optimization &
Random search, local search, simulated annealing, genetic algorithm, classical EDA, proposed search &
Assess search effectiveness under a common objective and evaluation budget\\

Model transfer &
ExtraTrees and alternative regression models &
Investigate dependence on the downstream predictive model\\

Participant-independent validation &
Nested LOSO &
Assess generalization across authenticated participants\\
\hline
\end{tabular}
\end{table}

All matched comparisons use consistent preprocessing, feature budgets, model configurations, validation partitions, and candidate-evaluation conditions. Optimization performance is evaluated using the best encountered objective, predictive error, runtime, unique candidate evaluations, and variability across random seeds. The number of actual model fits is additionally recorded to contextualize computational expenditure.

\subsection{Parameter Sensitivity and Configuration Selection}

The extended evaluation examines sensitivity to the feature budget and worst-range reliability coefficient using the configurations

\begin{equation}
\begin{aligned}
    k&\in\{4,6,8,10,15,20\},\\
    \beta&\in\{0,0.05,0.10,0.20,0.30,\\
    &\qquad 0.50,0.75,1.00\}.
\end{aligned}
\end{equation}

Other objective coefficients and optimization parameters initially follow Table~\ref{tab:experimental_config} of the main manuscript.

Because differently weighted objective functions are not directly comparable, configuration selection will use a common development-stage criterion, such as

\begin{equation}
    V_{\tau}(S)=
    \frac{L_{\mathrm{global}}(S)
    +\tau L_{\mathrm{worst}}(S)}
    {L_{\mathrm{ref}}},
    \label{eq:supp_validation_criterion}
\end{equation}

where $\tau\geq0$ is fixed before configuration comparison. Feature count and modality burden are reported alongside predictive performance to characterize accuracy--compactness trade-offs. The value of $\tau$ and any additional configuration-selection rules must be established using development data without reference to outer-fold test results.

\subsection{Paired Recorded-Group Bootstrap}

The preliminary statistical analysis compares RA-LS and QIFSXAI-REG using paired cluster bootstrap resampling of the 37 recorded groups in the held-out benchmark. Each bootstrap replicate samples recorded groups with replacement and retains all observations associated with each sampled group.

For bootstrap replicate $b$, the paired performance difference is

\begin{equation}
    \Delta^{(b)}
    =\mathrm{MAE}_{\mathrm{RA\text{-}LS}}^{(b)}
    -\mathrm{MAE}_{\mathrm{QIFSXAI\text{-}REG}}^{(b)}.
\end{equation}

Both methods are evaluated using identical resampled observations, including the multiplicities of repeatedly sampled groups. The percentile-based interval is calculated as

\begin{equation}
    \mathrm{CI}_{95\%}
    =\left[
    Q_{0.025}(\boldsymbol{\Delta}),
    Q_{0.975}(\boldsymbol{\Delta})
    \right],
\end{equation}

where $Q_a$ denotes the empirical quantile at probability $a$.

The reported median difference is $-3.27$~mg/dL, with a 95\% percentile interval of $[-3.87,-2.65]$~mg/dL. This interval is conditional on the observed recorded-group structure and frozen predictions. It does not account for model-retraining variability or establish participant-level population uncertainty.

\subsection{Participant-Level Performance and Statistical Comparisons}

For authenticated participant-independent evaluation, both observation-weighted and participant-weighted MAE will be reported. Let $n_p$ denote the number of evaluation observations for participant $p$, and $\mathrm{MAE}_p$ denote the corresponding participant-specific error. The two aggregation strategies are

\begin{equation}
\begin{aligned}
    \mathrm{MAE}_{\mathrm{participant}}
    &=\frac{1}{N_p}
    \sum_{p=1}^{N_p}\mathrm{MAE}_p,\\
    \mathrm{MAE}_{\mathrm{observation}}
    &=\frac{\sum_{p=1}^{N_p}n_p\mathrm{MAE}_p}
    {\sum_{p=1}^{N_p}n_p}.
\end{aligned}
\end{equation}

Participant-weighted evaluation prevents individuals with longer recording durations from disproportionately influencing the aggregate performance estimate.

For each participant, the paired performance difference between the proposed method and a baseline is defined as

\begin{equation}
    d_p=\mathrm{MAE}_{p,\mathrm{CGM}}
    -\mathrm{MAE}_{p,\mathrm{baseline}}.
\end{equation}

Aggregate MAE and worst-range MAE serve as the primary regression outcomes. Comparisons against the strongest conventional baseline, the full-feature model, and matched QIFSXAI-REG should be specified before examining final participant-held-out predictions. Where multiple formal hypothesis tests are conducted within a defined comparison family, Holm correction will be applied.

Given the limited number of original PhysioCGM participants and overlapping LOSO development partitions, statistical interpretation will emphasize paired effect sizes, individual participant outcomes, uncertainty intervals, and practical improvement rather than significance alone.

\subsection{Complementary Glycemic State Evaluation}

In addition to the classification metrics reported in the main manuscript, disagreement between regression-derived and direct classification predictions can be summarized using the normalized ordinal disagreement score

\begin{equation}
    D_{\mathrm{norm}}=
    \frac{1}{4N_{\mathrm{eval}}}
    \sum_{i=1}^{N_{\mathrm{eval}}}
    \left|\hat{c}_i^{\mathrm{reg}}
    -\hat{c}_i^{\mathrm{cls}}\right|.
\end{equation}

This measure ranges from zero to one and characterizes disagreement between the two predictive pathways. Agreement does not establish prediction correctness, and disagreement is not interpreted as calibrated predictive uncertainty.

All glycemic-range proportions remain observation-based diagnostics rather than clinically validated continuous glucose monitoring metrics.

\section{Robustness, Feature Stability, and Additional Results}
\label{supp:additional_results}

This section presents supplementary experimental evidence concerning measurement provenance, modality-specific predictive utility, glycemic distribution errors, and feature stability. The reported results originate from the preliminary experiments and do not constitute validation of the integrated QIFSXAI-CGM optimizer.

\subsection{Source-Specific Glucose Estimation}

Table~\ref{tab:supp_source_results} summarizes the preliminary regression performance across the three analytical settings before introducing reliability-aware feature selection.

\begin{table}[!h]
\centering
\caption{Source-specific glucose estimation performance before the reliability-aware extension. MAE and RMSE are expressed in mg/dL.}
\label{tab:supp_source_results}
\small
\begin{tabular}{l c c c c l}
\hline
\textbf{Analytical Setting} & \textbf{Test $n$} & \textbf{MAE} & \textbf{RMSE} & $\boldsymbol{R^2}$ & \textbf{Interpretation}\\
\hline
Nature source controlled & 873 & 0.94 & 1.31 & 0.99 & Synthetic optical evidence\\
PhysioCGM derived & 1,101 & 20.83 & 29.63 & 0.67 & Primary wearable benchmark\\
Pooled canonical & 2,358 & 15.76 & 25.25 & 0.74 & Heterogeneous benchmark\\
\hline
\end{tabular}
\end{table}

The substantial performance differences emphasize the importance of measurement provenance. The exceptionally low error in the Nature-labeled setting may reflect statistical dependencies introduced during synthetic data construction rather than authentic optical glucose measurement. Consequently, the PhysioCGM-derived wearable benchmark provides the primary evaluation setting for reliability-aware feature selection.

\subsection{Modality-Specific Predictive Performance}

The preliminary modality-stack experiments further investigate predictive utility under different combinations of optical and physiological attributes.

\begin{table}[!h]
\centering
\caption{Representative modality-stack configurations from the preliminary source-specific experiments.}
\label{tab:supp_modality_results}
\small
\begin{tabular}{l l c}
\hline
\textbf{Analytical Setting} & \textbf{Feature Configuration} & \textbf{MAE (mg/dL)}\\
\hline
Nature source controlled & Optical attributes, primary physiological features, BVP, and EDA & 2.24\\
PhysioCGM derived & BVP, EDA, wrist temperature, and movement & 20.96\\
\hline
\end{tabular}
\end{table}

These results describe predictive behavior within distinct measurement and data-construction settings. They do not establish the incremental contribution of authentic optical sensing, which requires synchronized optical, wearable physiological, and reference glucose measurements collected under a common acquisition protocol.

\subsection{Glycemic Distribution Error}

To complement the range-distribution analysis in the main manuscript, the discrepancy between reference and predicted glycemic-state proportions is quantified using total variation distance:

\begin{equation}
    D_{\mathrm{TV}}=
    \frac{1}{2}\sum_{r\in\mathcal{R}}
    \left|\pi_r^{\mathrm{ref}}-\pi_r^{\mathrm{pred}}\right|,
\end{equation}

where $\pi_r^{\mathrm{ref}}$ and $\pi_r^{\mathrm{pred}}$ denote the reference and predicted proportions, respectively, expressed on the unit interval.

The corresponding recorded-group-level distribution error is defined as

\begin{equation}
    E_r^{\mathrm{group}}=
    \frac{100}{N_g}
    \sum_{g=1}^{N_g}
    \left|\pi_{g,r}^{\mathrm{ref}}
    -\pi_{g,r}^{\mathrm{pred}}\right|,
\end{equation}

where $N_g$ denotes the number of held-out recorded groups.

\begin{table}[!h]
\centering
\caption{Reference and predicted glycemic-state proportions for the preliminary RA-LS regression model. Differences and group-level errors are expressed in percentage points (pp).}
\label{tab:supp_distribution_errors}
\small
\begin{tabular}{l c c c c}
\hline
\textbf{Glycemic State} & \textbf{Reference (\%)} & \textbf{Prediction (\%)} & \textbf{Difference (pp)} & \textbf{Group Error (pp)}\\
\hline
Level-2 hypoglycemia & 2.27 & 0.00 & $-2.27$ & 1.71\\
Level-1 hypoglycemia & 4.27 & 0.36 & $-3.91$ & 4.35\\
Target range & 74.75 & 87.83 & $+13.08$ & 14.93\\
Level-1 hyperglycemia & 17.08 & 11.53 & $-5.55$ & 6.91\\
Level-2 hyperglycemia & 1.63 & 0.27 & $-1.36$ & 2.11\\
\hline
\end{tabular}
\end{table}

The reported distributions yield a total variation distance of approximately 0.131. Across the 37 held-out recorded groups, the target range exhibits the largest mean absolute proportion error, at 14.93 percentage points. These findings demonstrate persistent regression compression toward the dominant glucose range despite improvements in aggregate and worst-range MAE. The reported quantities characterize record-based prediction behavior rather than clinically validated time-in-range measurements.

\subsection{Feature and Modality Stability}

Feature-selection stability characterizes the consistency of selected attributes across repeated development partitions or stochastic optimization runs. Let $\hat{S}^{(b)}$ denote the feature subset obtained in repetition $b$, where $b=1,\ldots,B_{\mathrm{stab}}$. Feature and modality selection frequencies are defined as

\begin{equation}
\begin{aligned}
    \mathrm{SF}_j
    &=\frac{1}{B_{\mathrm{stab}}}
    \sum_{b=1}^{B_{\mathrm{stab}}}
    \mathbb{I}(j\in\hat{S}^{(b)}),\\
    \mathrm{MF}_m
    &=\frac{1}{B_{\mathrm{stab}}}
    \sum_{b=1}^{B_{\mathrm{stab}}}
    u_m(\hat{S}^{(b)}),
\end{aligned}
\end{equation}

where $u_m(S)$ denotes the modality-activation indicator defined in Eq.~\eqref{eq:acquisition_burden} of the main manuscript.

Pairwise subset stability can additionally be quantified using the Jaccard coefficient:

\begin{equation}
    J(S_a,S_b)=
    \frac{|S_a\cap S_b|}{|S_a\cup S_b|}.
\end{equation}

The preliminary training-group perturbation results reported in Table~\ref{tab:selected_features} of the main manuscript identify six attributes with 100\% selection frequency and three with 80\% frequency. BVP variability and minimum movement intensity additionally exhibit 60\% selection frequency, although neither belongs to the final ten-feature RA-LS subset.

Modality-level stability and pairwise Jaccard similarity remain to be evaluated systematically for the integrated optimizer. Training-group perturbations and stochastic search repetitions will be examined separately to distinguish sensitivity to data composition from optimization variability.

\subsection{Permutation Importance}

The earlier PhysioCGM regression analysis investigates model dependence on physiological attributes using permutation importance. For feature $j$, the corresponding importance is expressed as

\begin{equation}
    \mathrm{PI}_j=
    \mathrm{MAE}_{\mathrm{perm}(j)}
    -\mathrm{MAE}_{\mathrm{original}},
\end{equation}

where $\mathrm{MAE}_{\mathrm{perm}(j)}$ denotes prediction error after permuting feature $j$ while retaining the fitted model.

\begin{table}[!h]
\centering
\caption{Leading reported permutation-importance values from the earlier PhysioCGM regression experiment.}
\label{tab:supp_permutation_importance}
\small
\begin{tabular}{lr}
\hline
\textbf{Physiological Attribute} & $\boldsymbol{\Delta}$\textbf{MAE (mg/dL)}\\
\hline
Wrist temperature maximum & 6.29\\
Wrist temperature mean & 6.12\\
Skin conductance minimum & 6.00\\
Skin conductance mean & 5.26\\
Skin conductance maximum & 4.45\\
Movement intensity mean & 4.22\\
\hline
\end{tabular}
\end{table}

The importance pattern in Table~\ref{tab:supp_permutation_importance} is broadly consistent with the physiological composition of the RA-LS-selected representation. However, these values originate from an earlier regression experiment and must not be attributed directly to RA-LS or the proposed integrated QIFSXAI-CGM optimizer. Permutation importance reflects model-dependent predictive association rather than physiological causality or glucose specificity.

\subsection{Extended Robustness Assessment}

Beyond the preliminary five-repeat recorded-group sensitivity analysis, the extended evaluation will investigate measurement perturbations, missing modalities, and stochastic optimization variability.

\begin{table}[!h]
\centering
\caption{Proposed robustness experiments for the integrated QIFSXAI-CGM framework.}
\label{tab:supp_robustness_protocol}
\small
\begin{tabular}{lll}
\hline
\textbf{Experiment} & \textbf{Perturbation} & \textbf{Evaluation Outcome}\\
\hline
Measurement noise & Controlled noise added to physiological attributes & MAE and WRMAE degradation\\
Missing modality & Removal of individual sensing modalities & Predictive performance loss\\
Recorded-group perturbation & Repeated group-disjoint partitions & Performance and feature stability\\
Optimizer variability & Independent search seeds under fixed data partitions & Objective, runtime, and subset variability\\
Participant variation & Authenticated participant-held-out evaluation & Individual and aggregate prediction errors\\
\hline
\end{tabular}
\end{table}

Perturbation magnitudes and missing-data handling procedures must be established using development data. The resulting robustness estimates will characterize sensitivity under controlled experimental conditions and should not be interpreted as evidence of validated physical sensor fault tolerance or clinical monitoring reliability.

\section{Reproducibility and Prospective Validation}
\label{supp:reproducibility}

\subsection{Experimental Reproducibility}

Each experimental run should be associated with a reproducibility record containing the dataset version, candidate feature definitions, partition identifiers, preprocessing settings, objective coefficients, downstream model configuration, optimizer parameters, random seeds, and computational budget. These records distinguish historical experiments from subsequent integrated QIFSXAI-CGM evaluations and enable independent verification of the reported findings.

Table~\ref{tab:supp_reproducibility} summarizes the artifacts required to reproduce the complete experimental pipeline.

\begin{table}[!h]
\centering
\caption{Required reproducibility artifacts for QIFSXAI-CGM.}
\label{tab:supp_reproducibility}
\small
\begin{tabular}{ll}
\hline
\textbf{Component} & \textbf{Required Artifacts}\\
\hline
Dataset & Dataset version, feature dictionary, provenance mapping, and target-integrity audit\\
Partitioning & Training, validation, and test manifests with authenticated group or participant identifiers\\
Preprocessing & Missing-value handling, feature transformations, and training-derived relevance estimates\\
Optimization & Objective coefficients, search parameters, random seeds, evaluated masks, and objective histories\\
Predictive modeling & Regression and classification configurations, selected subsets, and fitted model settings\\
Evaluation & Observation-level predictions, reference targets, performance metrics, and statistical resampling outputs\\
Computational environment & Source code, software dependencies, package versions, hardware specifications, and runtime records\\
\hline
\end{tabular}
\end{table}

Observation-level predictions should be retained to support independent reconstruction of regression metrics, glycemic-state confusion matrices, range-specific errors, and paired statistical comparisons. Dataset and implementation availability must comply with the corresponding source licenses, data-use agreements, and redistribution requirements.

\subsection{Prospective Validation Roadmap}

The transition from retrospective glucose estimation to practical non-invasive glucose sensing requires progressive validation of the computational framework, measurement authenticity, participant generalization, and clinical utility. The proposed validation stages are summarized in Table~\ref{tab:supp_validation_roadmap}.

\begin{table}[!h]
\centering
\caption{Proposed validation roadmap beyond the preliminary experiments.}
\label{tab:supp_validation_roadmap}
\small
\begin{tabular}{m{3.8cm} m{6.90cm} m{4.80cm}}
\hline
\textbf{Stage} & \textbf{Required Investigation} & \textbf{Expected Evidence}\\
\hline
I. Benchmark authentication & Verify participant identities, measurement provenance, temporal alignment, and target integrity & Authenticated evaluation benchmark\\

II. Algorithmic validation & Complete integrated optimization, ablation, matched baseline comparisons, and sensitivity analysis & Evidence of methodological contribution\\

III. Participant independent validation & Conduct nested LOSO and subsequent external-cohort evaluation & Evidence of predictive generalization\\

IV. Multimodal sensing validation & Acquire synchronized optical, wearable physiological, and reference glucose measurements & Evidence of incremental sensing utility\\

V. Clinical and hardware assessment & Investigate glucose agreement, uncertainty calibration, event-level recognition, energy consumption, and acquisition burden & Evidence supporting practical sensing feasibility\\
\hline
\end{tabular}
\end{table}

The immediate priority is to complete benchmark authentication and controlled validation of the integrated QIFSXAI-CGM optimizer. Subsequent investigations should distinguish wearable-only, optical-only, and combined sensing configurations using prospectively synchronized measurements. Human-participant studies must be conducted under appropriate institutional approval and informed-consent procedures.

The present findings support continued investigation of compact, range-aware physiological feature selection. They do not establish clinical device accuracy, suitability for treatment decisions, validated continuous glucose monitoring, or quantum computational advantage.

\end{document}